\documentclass[11pt]{article}

\usepackage[preprint]{acl}

\usepackage{times}
\usepackage{latexsym}
\usepackage[T1]{fontenc}
\usepackage[utf8]{inputenc}
\usepackage{microtype}
\usepackage{inconsolata}
\usepackage{graphicx}
\usepackage{booktabs}
\usepackage{amsmath}
\usepackage{amssymb}
\usepackage{adjustbox}
\usepackage{float}
\newcommand{\acc}{\mathrm{acc}}

\title{How Compression Breaks Long Chain-of-Thought:\\Collapse, Dilation and Non-Termination}

\author{Beatriz Almeida Felicio \\
  Instituto de Informática (INF), Universidade Federal de Goiás (UFG) \\
  \texttt{beatrizfelicio@discente.ufg.br}}

\begin{document}
\maketitle

\begin{abstract}
Compressed reasoning models are usually validated by one accuracy value at one generation budget, which hides how long chain-of-thought breaks. We study 84 compressed variant--task combinations of six reasoning models from three families, on math, science, general reasoning and code. Severe compression (3-bit weights or 50\% sparsity) raises non-termination in 48 of 49 combinations (Holm-corrected), in two forms. Pruning and uncalibrated 3-bit quantization mostly produce token-periodic loops, of which doubling the budget resolves 1\%; GPTQ at 3 bits mostly produces long traces without a loop, many of which end within a doubled budget. Forcing an answer recovers a median of 20\% of the loss, so the failure is not mainly one of stopping. Real llama.cpp kernels reproduce it, including total non-termination in a 1-bit format. Practical guidance follows: calibrated 4-bit quantization of a larger model is close to a smaller dense model at equal weight memory while 3-bit is not, calibration length matters for 3-bit GPTQ, and a causal loop detector approaches the accuracy of forcing an answer with 29--64\% fewer tokens for loop-dominated compressors. Compression does not make repetition more self-reinforcing; compressed models start loops from states that the dense model leaves.
\end{abstract}

\section{Introduction}

Reasoning models spend thousands of tokens before answering, and they are increasingly deployed compressed, yet compressed reasoning models are usually validated by their accuracy at a single generation budget \citep{liu2025quantization,zhang2025compression}. That low-bit reasoning models fall into repetitive loops or exhaust their budget has been reported as the motivation for training them on their own trajectories \citep{chen2026onpolicy,zheng2026rightonq}. What a practitioner needs to know is less settled: whether this non-termination is a real change in the reasoning or an artifact of the budget or of stopping, whether it persists with stronger compressors, real kernels and other model families, and what can be done about it at deployment without retraining.

This paper is a diagnostic study of these questions. We study 84%
 compressed variant--task combinations (weight quantization and pruning, including SparseGPT, 2:4 sparsity and rotation-based quantization) of six reasoning models from three families, on MATH-500, GPQA-Diamond, 23 BIG-Bench Hard tasks, HumanEval and LiveCodeBench, with paired bootstrap confidence intervals throughout. Each question gets a dedicated test: exact extension of truncated traces to a doubled budget, forced answers, continuation of identical prefixes by the dense and the compressed model, and paired comparisons across compressors, calibration, real kernels and families. Our contributions (summarized in Table~\ref{tab:summary}):

\begin{itemize}
\item \textbf{A diagnosis of how compressed reasoning fails} (\S\ref{sec:failure}, \S\ref{sec:forced}). Severe compression makes reasoning fail to terminate, and a larger budget or an earlier stop repairs it only partly. In all 22 severe variants of the main grid (3-bit weights or 50\% sparsity), more traces exhaust a 16k-token budget without an answer. At 32k tokens dense models almost always terminate, whereas only 1\% of loops resolve; long traces without a loop, the main failure of GPTQ-W3, are partly a matter of budget. Across 12 severe combinations of three models and two tasks, forcing an answer recovers 1--43\% of the loss (median 20\%). The failure holds with stronger compressors, real llama.cpp kernels, code tasks and a third model family.
\item \textbf{Deployment guidance} (\S\ref{sec:failure}, \S\ref{sec:forced}). At equal weight memory, calibrated 4-bit quantization of a larger model loses at most 0.015 against a smaller dense model, while every 3-bit variant loses and spends more tokens. Calibration length matters for 3-bit GPTQ. A causal loop detector that closes the reasoning at detection matches the accuracy of forcing an answer at the budget with 29--64\% fewer tokens for loop-dominated compressors, without a significant loss in any of 67 dense and compressed model--task combinations.
\item \textbf{Evidence on how compressed models enter loops} (\S\ref{sec:mech}). Compression does not make repetition more self-reinforcing, on synthetic or on natural loops. From the same prefixes the compressed model starts loops that the dense model does not, also from prefixes of dense traces sampled without regard to their outcome; this holds strongly for RTN-W3 and SparseGPT and weakly, but significantly, for Wanda. GPTQ-W3 instead fails to conclude without repeating.
\end{itemize}

\begin{table}[H]
  \centering\footnotesize\setlength{\tabcolsep}{3pt}
  \begin{tabular}{@{}p{0.46\columnwidth}p{0.44\columnwidth}r@{}}
  \toprule
  finding & key evidence & \S \\
  \midrule
  Severe compression causes non-termination & 48 of 49 severe combinations (Holm) & \ref{sec:failure} \\
  Loops are not a budget artifact & 16 of 1,508 loops end by 32k & \ref{sec:failure} \\
  It is not mainly a failure to stop & forcing an answer recovers 20\% (median) & \ref{sec:forced} \\
  It holds beyond the main grid & stronger compressors, real kernels, calibration, code, 3 families & \ref{sec:failure} \\
  Compressed models start loops from dense states & loop rate $+0.03$ to $+0.22$ from dense prefixes & \ref{sec:mech} \\
  Repetition is not more self-reinforcing & equal rise in repeated-span probability & \ref{sec:mech} \\
  4-bit larger model $\approx$ smaller dense model at equal memory & loss $\le 0.015$; 3-bit always worse & \ref{sec:failure} \\
  Loop detection saves tokens & 29--64\% fewer, no significant loss & \ref{sec:forced} \\
  \bottomrule
  \end{tabular}
  \caption{Main findings and the evidence behind them.}
  \label{tab:summary}
\end{table}

We also find that compressed Qwen3 models fail differently from smaller dense Qwen3 models of equal accuracy, a contrast absent in a small R1-distilled model (\S\ref{sec:failure}); that mild compression mainly rescales the budget axis, a descriptive summary that is consistent with opposite reports on reasoning length (\S\ref{sec:budget}); and we report negative results, including a pre-registered prediction that failed (\S\ref{sec:negative}).

\section{Related work}

\paragraph{Compressed reasoning models.}
\citet{liu2025quantization} find that model size, origin and task difficulty determine the degradation of quantized reasoning models, and that their outputs are not longer; \citet{lotfi2026quantized} report longer chains under aggressive quantization, attribute failures to overthinking and penalize hesitation tokens. \citet{zhang2025compression} protect the most damaged weights, \citet{lucas2025rac} calibrate pruning on the model's own chains of thought, and \citet{lee2026reqat} train the quantized model on low-entropy decisions. Aggregate accuracy and perplexity are known to hide behavioral changes of compressed models \citep{dutta2024accuracy,jaiswal2024compressing}.

\paragraph{Loops in compressed models.}
Quantization-aware training on the model's own trajectories \citep{chen2026onpolicy,zheng2026rightonq,wang2026trace} is motivated by loops and exhausted budgets in low-bit models. We do not claim to discover these failures. We test whether they are budget or stopping artifacts, examine how compressed models enter loops, compare them with the parent and with smaller models, and derive a training-free decoding policy; we propose no compression or training method.

\paragraph{Repetition and stopping.}
Repetition is a known failure of neural text generation \citep{holtzman2020degeneration,welleck2020unlikelihood} that reinforces itself once started \citep{xu2022loop}. Ending the reasoning at a fixed budget is a standard test-time control \citep{muennighoff2025s1}, and overthinking has been documented in uncompressed models \citep{chen2024overthinking}.

\section{Setup}
\label{sec:setup}

\paragraph{Models and compression.}
We use Qwen3-1.7B, 4B, 8B and 14B in thinking mode \citep{yang2025qwen3} and DeepSeek-R1-Distill-Llama-8B \citep{deepseek2025r1} (R1-Llama-8B), which differs in architecture family and training recipe, and, as a third family, Phi-4-mini-reasoning \citep{xu2025phi4mini} (3.8B; MATH only). As natively smaller dense references we use Qwen3-0.6B and DeepSeek-R1-Distill-Qwen-1.5B (R1-Qwen-1.5B), which are not compressed. Compression is simulated by dequantizing weights to bf16, which isolates distributional effects from kernel effects; for unstructured sparsity this is exactly the computation of a dense kernel with zeroed weights, and for quantization we check real 4-, 3-, 2- and 1-bit kernels and float16 activations (\S\ref{sec:failure}). We apply round-to-nearest quantization (RTN; W8/W4/W3, group size 128 or per channel), GPTQ \citep{frantar2023gptq} (W4/W3, group size 128 or 64, calibrated on C4; \citealp{raffel2020t5}), Wanda \citep{sun2024wanda} (30/40/50\% unstructured sparsity), and the released AWQ-W4 checkpoints \citep{lin2024awq}. In plain terms, RTN rounds each weight to the nearest of $2^b$ levels within groups of 128 weights; GPTQ and AWQ also round, but choose the rounding to preserve each layer's output on calibration text; Wanda zeroes the weights with the smallest magnitude times input scale, without adjusting the others. Implementations of GPTQ and SparseGPT follow the reference algorithms; for SparseGPT we checked that masks match the official code on the same Hessian (99.97\% of entries). All calibrated compressors use 128 sequences of 512 tokens, shorter than the 2,048 tokens of the original papers; \S\ref{sec:failure} reports the effect of this choice.

\paragraph{Stronger compressors.}
To test whether stronger compressors avoid the failure, we add SparseGPT \citep{frantar2023sparsegpt}, which prunes with a second-order criterion and adjusts the remaining weights, at 50\% unstructured and at 2:4 sparsity, Wanda at 2:4 (two zeros in every four consecutive weights, a pattern that GPUs accelerate), and GPTQ-W3 with incoherence processing by random orthogonal rotations of the inputs and outputs of each layer, as in QuIP and QuaRot \citep{chee2023quip,ashkboos2024quarot}, on Qwen3-4B and 8B (MATH), and SparseGPT-50\% and rotated GPTQ-W3 also on R1-Llama-8B and Phi-4-mini-reasoning (MATH) and on Qwen3-4B (GPQA, HumanEval). Embeddings, normalization layers and the output head remain in bf16. Each configuration costs about one H100-hour (1,200 traces of up to 16k tokens), so we run the full grid on Qwen3 and MATH and extend selected severe and mild compressors to other families and tasks; Limitations lists what is covered where.

\paragraph{Definitions.}
We call compressors with 3-bit weights or 50\% sparsity \emph{severe} and all others \emph{mild}, a definition fixed by bit width and sparsity rather than by the observed damage; the results below also hold when variants are grouped by their observed accuracy loss. To summarize how accuracy depends on the reasoning budget $b$, we fit $\acc_Q(b)\approx\alpha\,\acc_D(b/\kappa)$ for each compressed model $Q$ and its dense parent $D$ (\S\ref{sec:budget}): $\alpha$ is the share of the dense model's accuracy that the compressed model retains, and $\kappa$ the factor by which it needs more ($\kappa>1$) or fewer ($\kappa<1$) tokens to reach it. We say that a variant \emph{collapses} when $\alpha$ is small, call a trace \emph{non-terminating} when it exhausts the budget without an answer, and call $\kappa\neq1$ a budget \emph{dilation}. The severity rule misclassifies the smallest model, for which some 4-bit variants already collapse, and, in the opposite direction, Qwen3-32B under 50\% sparsity (\S\ref{sec:failure}).

\paragraph{Tasks.}
We use MATH-500 \citep{hendrycks2021math,lightman2024verify} (300 of the 500 problems), GPQA-Diamond \citep{rein2023gpqa} (198 problems; options shuffled with a fixed seed), and BIG-Bench Hard \citep{suzgun2023bbh} (300 problems from 23 tasks, excluding the two arithmetic tasks and the two with long free-form outputs). The MATH and BBH subsets are unstratified uniform samples under a fixed seed. For code we use all 164 HumanEval problems \citep{chen2021codex}, graded by executing the problem's tests on the function in the last code block of the answer, and the 175 LiveCodeBench problems dated January--April 2025, graded on all their public and private tests.

\paragraph{Decoding and statistics.}
Each problem receives four samples with temperature 0.6, top-$p$ 0.95, top-$k$ 20 and a budget of 16,384 tokens, served with vLLM \citep{kwon2023vllm}; dense and compressed models share the engine and settings. Answers are graded with math-verify (MATH), the option letter (GPQA) or a normalized string match (BBH). We report per-problem means with 95\% confidence intervals from 2,000 bootstrap resamples of problems; paired comparisons resample problems jointly. Where we count significant changes over many variants, we also apply Holm's correction over all 84 combinations, using sign-flip permutation tests over problems.

\section{How compressed models fail}
\label{sec:failure}

We classify every trace that does not end with a correct answer within 16k tokens as a \emph{wrong answer} (the trace terminated) or as \emph{non-terminating} (the budget ran out), and split non-terminating traces into loops (Appendix~\ref{app:loops}) and long traces without a loop. We report rates over all traces, whose denominator is fixed, and the non-terminating share of errors, which describes how a model fails independently of how often. All models of a task answer the same problems, so differences between models are bootstrapped over problems jointly.

\paragraph{Compression and the parent.}
Severe compression raises non-termination in all 22 severe variants of the main grid (Table~\ref{tab:failure}; Appendix Table~\ref{tab:failurepaired}). Over all 84 combinations, the rise survives Holm's correction in 48 of 49 severe and 8 of 35 mild ones, and its size follows the observed accuracy loss (Spearman 0.92), so the result does not rest on our a priori severity label. Loops dominate under RTN-W3 and Wanda-50\%, whereas GPTQ-W3 mostly produces long traces without a loop. Non-termination is not the only failure: wrong answers grow more than non-termination for R1-Llama-8B with RTN-W3 and for Qwen3-4B with GPTQ-W3 on BBH.

\begin{table}[H]
  \centering\scriptsize\setlength{\tabcolsep}{2pt}
  \adjustbox{max width=\columnwidth}{{\renewcommand{\arraystretch}{1.12}
\begin{tabular}{lrrlll}
\toprule
model & $\acc$ (16k) & trunc. & non-term./err. & loop/err. & long/err. \\
\midrule
Qwen3-4B + RTN-W3 & 0.181 & 0.774 & 0.95 {\scriptsize [0.93, 0.96]} & 0.87 {\scriptsize [0.84, 0.89]} & 0.08 {\scriptsize [0.06, 0.09]} \\
Qwen3-4B + Wanda 50\% & 0.427 & 0.509 & 0.89 {\scriptsize [0.86, 0.92]} & 0.86 {\scriptsize [0.82, 0.89]} & 0.03 {\scriptsize [0.02, 0.04]} \\
Qwen3-8B + Wanda 50\% & 0.504 & 0.465 & 0.94 {\scriptsize [0.91, 0.97]} & 0.81 {\scriptsize [0.76, 0.85]} & 0.13 {\scriptsize [0.10, 0.16]} \\
Qwen3-4B + GPTQ-W3 & 0.575 & 0.380 & 0.89 {\scriptsize [0.85, 0.93]} & 0.05 {\scriptsize [0.03, 0.07]} & 0.85 {\scriptsize [0.80, 0.88]} \\
Qwen3-0.6B (dense) & 0.735 & 0.085 & 0.32 {\scriptsize [0.25, 0.39]} & 0.02 {\scriptsize [0.01, 0.04]} & 0.30 {\scriptsize [0.23, 0.36]} \\
Qwen3-1.7B + Wanda 30\% & 0.736 & 0.157 & 0.59 {\scriptsize [0.52, 0.67]} & 0.13 {\scriptsize [0.09, 0.17]} & 0.46 {\scriptsize [0.39, 0.54]} \\
Qwen3-1.7B + GPTQ-W4 & 0.750 & 0.163 & 0.65 {\scriptsize [0.57, 0.74]} & 0.09 {\scriptsize [0.05, 0.13]} & 0.57 {\scriptsize [0.48, 0.66]} \\
Qwen3-8B + GPTQ-W3 & 0.797 & 0.172 & 0.85 {\scriptsize [0.77, 0.90]} & 0.02 {\scriptsize [0.00, 0.03]} & 0.83 {\scriptsize [0.76, 0.89]} \\
Qwen3-14B + Wanda 50\% & 0.835 & 0.130 & 0.79 {\scriptsize [0.69, 0.87]} & 0.24 {\scriptsize [0.17, 0.31]} & 0.55 {\scriptsize [0.45, 0.65]} \\
Qwen3-4B + RTN-W4 (per-ch.) & 0.867 & 0.076 & 0.57 {\scriptsize [0.45, 0.68]} & 0.04 {\scriptsize [0.01, 0.08]} & 0.52 {\scriptsize [0.41, 0.64]} \\
Qwen3-1.7B (dense) & 0.892 & 0.053 & 0.49 {\scriptsize [0.36, 0.62]} & 0.02 {\scriptsize [0.00, 0.06]} & 0.47 {\scriptsize [0.34, 0.60]} \\
Qwen3-4B (dense) & 0.934 & 0.045 & 0.68 {\scriptsize [0.52, 0.84]} & 0.01 {\scriptsize [0.00, 0.04]} & 0.67 {\scriptsize [0.51, 0.83]} \\
Qwen3-8B (dense) & 0.947 & 0.034 & 0.64 {\scriptsize [0.47, 0.80]} & 0.03 {\scriptsize [0.00, 0.09]} & 0.61 {\scriptsize [0.43, 0.77]} \\
\bottomrule
\end{tabular}

}
}
  \caption{How models fail on MATH-500 (16k budget), sorted by accuracy: accuracy, truncated share of all traces, and share of errors that did not terminate (non-term./err.), split into loops and long traces without a loop (95\% bootstrap CIs over problems). GPQA, BIG-Bench Hard and the R1-Distill family are in Appendix Table~\ref{tab:failuremore}. GPTQ variants are calibrated on 512-token sequences; with 2,048 tokens GPTQ-W3 is more accurate, but its non-termination stays above the parent's (Table~\ref{tab:robustmain}).}
  \label{tab:failure}
\end{table}

\paragraph{Compression versus a smaller model.}
Paired with natively smaller dense models of equal accuracy (within 0.03; Appendix Table~\ref{tab:matched}), compressed Qwen3 models with a larger parent have the larger non-terminating share of errors in 10 of 11 pairs; on GPQA, for example, 34\% [28, 40] for Qwen3-4B with GPTQ-W3 against 5\% [3, 8] for Qwen3-0.6B, both at 0.24. The contrast does not transfer to the R1-Distill family: R1-Qwen-1.5B already has as many non-terminating errors (43\%) as R1-Llama-8B with GPTQ-W3 (41\%). Non-termination thus distinguishes compressed models from smaller Qwen3 models, not from small reasoners in general.

\paragraph{Budget.}
Non-termination is measured at 16k tokens, half the length recommended for Qwen3. Continuing every truncated trace by another 16k tokens with the same sampler yields exactly a sample under a 32k budget (23 models and variants; Appendix Table~\ref{tab:extend}). Loops almost never resolve (16 of 1,508), and dense models' non-termination falls to at most 1.1\%. GPTQ-W3 is partly slow rather than stuck: on Qwen3-4B its accuracy rises from 0.575 to 0.672, and 44\% of its long traces end within 32k while 46\% turn into loops. Its non-termination at 32k is still 45 times the dense model's, and in all 12 severe variants extended it remains above the parent's rate at 16k.

\paragraph{Generality.}
The failure is not specific to mathematics, to two families or to weak compressors (Appendix Table~\ref{tab:extfailure}). Non-termination rises in every severe variant on HumanEval (5 of 5), LiveCodeBench (5 of 5) and Phi-4-mini-reasoning (3 of 3). On LiveCodeBench, dense models exhaust 16k tokens on 47\% of their traces, but by 32k they end 88--92\% of these, against 38\% for Qwen3-8B with GPTQ-W3. SparseGPT is at least as damaging as Wanda (Qwen3-4B: 0.229 against 0.427; Table~\ref{tab:strong}), although it matches the official implementation and, in the two layers we checked, reconstructs 26 of 28 weight matrices more accurately than Wanda; 2:4 sparsity leaves every Qwen3-4B trace unfinished. Random rotations raise GPTQ-W3 on Qwen3-4B from 0.575 to 0.828, but non-termination still rises over the parent, and rotation does not rescue Phi-4-mini-reasoning (0.069). The form is not universal: on GPQA, rotated GPTQ-W3 fails by wrong answers, with less non-termination than its parent.

\begin{table}[H]
  \centering\small\setlength{\tabcolsep}{3pt}
  \adjustbox{max width=\columnwidth}{\begin{tabular}{llrrrrl}
\toprule
model & compressor & acc. & $\alpha$ & non-term. & loops/err. & $\Delta$ non-term.\ vs.\ parent \\
\midrule
Qwen3-4B & SparseGPT 50\% & 0.229 & 0.25 & 0.724 & 0.88 & +0.679 [+0.639, +0.718] \\
Qwen3-4B & SparseGPT 2:4 & 0.000 & 0.00 & 1.000 & 0.98 & +0.955 [+0.934, +0.973] \\
Qwen3-4B & Wanda 2:4 & 0.000 & 0.00 & 1.000 & 0.99 & +0.955 [+0.934, +0.973] \\
Qwen3-4B & GPTQ-W3 + rotation & 0.828 & 0.88 & 0.126 & 0.25 & +0.081 [+0.055, +0.110] \\
Qwen3-8B & SparseGPT 50\% & 0.482 & 0.50 & 0.451 & 0.79 & +0.417 [+0.372, +0.460] \\
Qwen3-8B & GPTQ-W3 + rotation & 0.847 & 0.97 & 0.121 & 0.12 & +0.087 [+0.063, +0.112] \\
\bottomrule
\end{tabular}
}
  \caption{Stronger compressors on MATH-500 (16k): accuracy, $\alpha$, non-terminating share of traces, share of errors that are loops, and paired change in non-termination against the dense parent (95\% CI over problems).}
  \label{tab:strong}
\end{table}

\paragraph{Calibration.}
The grid calibrates on 512-token sequences. We re-ran every GPTQ variant with the 2,048 tokens of the original papers (17 model--task combinations; Table~\ref{tab:robustmain}, Appendix Table~\ref{tab:recal}). Longer calibration helps GPTQ-W3 on Qwen3-4B (MATH: 0.575 to 0.723; HumanEval: 0.387 to 0.550) and slightly on Qwen3-8B, does not change it on Qwen3-14B, R1-Llama-8B or Phi-4-mini-reasoning, and makes Qwen3-1.7B collapse further (0.072 to 0.001). In all 10 GPTQ-W3 combinations, non-termination remains significantly above the dense parent's. The grid thus overstates the damage of GPTQ-W3 on Qwen3-4B in absolute terms, which matters for its accuracies in \S\ref{sec:forced}, but neither the failure nor its form depends on the calibration length. SparseGPT becomes slightly worse with longer calibration, and Wanda does not change (Appendix Table~\ref{tab:robust3}).

\begin{table}[H]
  \centering\small\setlength{\tabcolsep}{3pt}
  \adjustbox{max width=\columnwidth}{\begin{tabular}{lll}
\toprule
check (Qwen3-4B, MATH) & effect & 95\% CI \\
\midrule
GPTQ-W3, 2,048- vs 512-token calibration & accuracy $+$0.147 & [+0.112, +0.187] \\
\quad recalibrated vs dense parent & non-term.\ $+$0.152 & [+0.115, +0.189] \\
Q2\_K, real vs simulated kernel & accuracy +0.014 & [-0.003, +0.032] \\
IQ1\_S, real / simulated kernel & non-term.\ 0.999 / 1.000 & \\
FP8 KV cache, dense & accuracy +0.009 & [-0.002, +0.021] \\
FP8 KV cache, GPTQ-W3 & accuracy -0.081 & [-0.107, -0.057] \\
FP8 KV cache, Wanda 50\% & accuracy -0.052 & [-0.081, -0.027] \\
FP8 weights + activations, GPTQ-W3 & accuracy +0.021 & [-0.006, +0.047] \\
\bottomrule
\end{tabular}
}
  \caption{Robustness of the failure to calibration, real kernels and FP8 (paired differences, 95\% bootstrap intervals over problems). Full results in Appendix Tables~\ref{tab:recal} and~\ref{tab:robust3}.}
  \label{tab:robustmain}
\end{table}

\paragraph{Real kernels and precision.}
Simulation is exact for unstructured sparsity, and float16 activations change nothing measurable. Real llama.cpp kernels reproduce the simulation in six formats of Qwen3-4B and 1.7B, from mild damage to collapse: accuracy never differs significantly, real kernels leave slightly fewer traces unfinished in the two Q2\_K formats ($-0.03$ and $-0.06$), and in the 1-bit IQ1\_S format both leave every trace unfinished. Real 4-bit AWQ kernels match on Qwen3-4B and are slightly worse on Qwen3-8B ($-0.015$). In vLLM's FP8 path, FP8 weights and activations leave GPTQ-W3 and Wanda-50\% unchanged, whereas an FP8 KV cache (the stored attention keys and values) without calibrated scales lowers both and leaves the dense model unchanged (Table~\ref{tab:robustmain}). On Qwen3-32B, 50\% sparsity behaves like mild compression ($\alpha=0.93$; Appendix~\ref{app:robust}).

\paragraph{Equal memory.}
Against each smaller dense Qwen3 model with at least as much weight memory (Appendix Table~\ref{tab:memory}), calibrated 4-bit quantization of the next larger model uses 21--38\% less memory and loses at most 0.015 (Qwen3-4B AWQ-W4 at 2.7\,GB: 0.929, against 0.892 for Qwen3-1.7B at 3.4\,GB), whereas every 3-bit variant of the grid is less accurate and spends 9--174\% more tokens per query.

\section{How compressed models enter loops}
\label{sec:mech}

Loops could arise because compression makes an established repetition harder to leave, or because it makes the model start repeating from states where the dense model would continue reasoning. We test both (Appendix~\ref{app:mech}).

\paragraph{Repetition is not more self-reinforcing.}
On Qwen3-4B and 8B, following \citet{xu2022loop}, we append six copies of a 64-token span of the model's own reasoning and measure the probability of each copy. Repetition reinforces itself in both models, and compression does not strengthen it: in six variants, the rise in probability from the first to the sixth copy differs from the dense model's by $-0.08$ to $+0.03$, and the probability of the sixth copy by at most 0.05. The same holds on the models' own loops (six variants, 23--80 loops each): the compressed model assigns a higher probability to the first repetition of the cycle (0.95--0.98 against 0.92--0.96), and its rise over the next five repetitions is 0.006 to 0.027 smaller than the dense model's.

\paragraph{The compressed model enters repetition earlier.}
We cut looped traces of the compressed model half-way to the loop onset, 1k tokens before it and at the onset, and continue each prefix twice for 4k tokens with the dense and with the compressed model (Appendix Table~\ref{tab:contfull}). Over 17 variant--task combinations, the compressed model loops more often than the dense model at 46 of 51 cuts; from the onset, the dense model loops in a median of 54\% of continuations after pruning and 74\% after quantization, against 96\% and 91\%. Because the dense model's looping rises with how repetitive the inherited text is, we fit a logistic regression on the share of repeated 16-grams in the prefix.

Each 0.1 of prefix repetition multiplies the dense model's odds of looping by 2.0 [1.9, 2.1]. With fixed effects per variant--task combination and intervals bootstrapped over combinations and problems, a pruned model continues the same prefix into a loop with 10 [5.5, 19] times the dense model's odds and a 3-bit quantized model with 2.3 [1.6, 3.5] times; all 17 combinations point the same way (1.2 to 45 times)%
. With Qwen3-8B as a second dense reference, pruned models still loop more at every cut, but for RTN-W3 the difference is significant at two of three cuts and for GPTQ-W3 (25 traces) at none.

\paragraph{Prefixes sampled without selection.}
These prefixes were chosen because the compressed model looped from them, which favors it. We therefore sampled up to 100 traces per source still generating at 2k, 4k and 8k tokens, from the dense and from the compressed model, regardless of how they ended, and let both models continue each twice. The analysis, fixed in the code before the run, keeps prefixes that are not yet repeating and bootstraps over problems (Table~\ref{tab:rand}). From dense prefixes, the dense model never loops, whereas the compressed model loops in 22\% [17, 27] of continuations for RTN-W3, 11\% [7, 14] for SparseGPT-50\% and 3--4\% for Wanda-50\%, a small but significant excess on both Qwen3-4B and 8B. From the compressed models' own prefixes, every looping variant loops more than the dense model, by 0.16 to 0.24. GPTQ-W3 does not loop from either source; instead it ends less often than the dense model, slightly from dense prefixes (0.49 against 0.59) and far less from its own (0.19 against 0.54).

\begin{table}[H]
  \centering\small
  \adjustbox{max width=\columnwidth}{\begin{tabular}{lll}
\toprule
Qwen3 variant & dense prefixes & compressed prefixes \\
\midrule
4B RTN-W3 & +0.22 [+0.17, +0.27] & +0.20 [+0.15, +0.26] \\
4B SparseGPT & +0.11 [+0.07, +0.14] & +0.23 [+0.15, +0.30] \\
4B Wanda & +0.03 [+0.01, +0.05] & +0.24 [+0.19, +0.29] \\
8B Wanda & +0.04 [+0.02, +0.07] & +0.16 [+0.12, +0.20] \\
\midrule
4B GPTQ-W3, ends & 0.49 vs.\ 0.59 & 0.19 vs.\ 0.54 \\
\bottomrule
\end{tabular}
}
  \caption{Prefixes sampled without regard to their outcome (MATH, cuts at 2k, 4k and 8k tokens pooled): how much more often the compressed than the dense model continues the same prefix into a loop, with 95\% bootstrap intervals over problems; prefixes already repeating are excluded. For GPTQ-W3, which does not loop, the share of continuations that end (compressed vs.\ dense).}
  \label{tab:rand}
\end{table}

\begin{table}[H]
  \centering\small
  \fbox{\parbox{0.94\columnwidth}{\raggedright
  \textbf{Loop} (Qwen3-4B Wanda-50\%, MATH; period 52 tokens, from token 10.7k to the budget):\\
  \emph{``\dots But I think that the answer is 14 divided by sqrt(2) + 1. But that is not a fraction. But I think that the answer is 14 divided by sqrt(2) + 1. But that is not a fraction. \dots''}\\[3pt]
  \textbf{Long trace without a loop} (Qwen3-4B GPTQ-W3, MATH; last tokens before the budget):\\
  \emph{``\dots The second line's direction vector is (6, -1, 4). But wait, the first line's direction vector is (3, 2, -6) and the second line's direction vector is (6, -1, 4). But I need to calculate the dot product\dots{} Wait, the first line's direction vector is (3, 2, -6)\dots{} Wait, no, I need to find the direction vectors for each line. Actually, for the first line, the direction vector is (3, 2, -6)\dots''}}}
  \caption{Excerpts of the two failure forms. The loop repeats the same tokens exactly; the GPTQ-W3 trace restates the same facts with variation and re-checks them without concluding.}
  \label{tab:excerpts}
\end{table}

Because both models continue the same recorded states, these tests compare their next steps directly; what they do not identify is the internal change responsible. Compression thus makes the model start repeating from states that the dense model leaves, strongly after RTN-W3 and SparseGPT and weakly after Wanda, whose excess looping arises mostly on its own trajectories. GPTQ-W3 fails differently: its long traces repeat more 16-grams than the dense model's long traces (36\% against 10\% of the last 2k tokens on Qwen3-4B) without becoming periodic, and contain more re-checking (``wait'': 4.9 against 3.2 per 1k tokens). Table~\ref{tab:excerpts} shows one example of each form. This describes its failure to conclude but does not explain it.

\section{Derivation versus stopping}
\label{sec:forced}

A model may fail at a given budget because its reasoning does not yet contain a recoverable answer or because it contains one but the model does not stop. To distinguish the two operationally, we close the compressed model's own reasoning at budget $b$ with the end-of-thinking marker and let the same model answer with at most 768 tokens (Table~\ref{tab:forced}). Because the answer can itself contain reasoning, forced accuracy is an upper bound on what the prefix makes recoverable, so the conclusion below, that forcing recovers little, is conservative. Under mild compression, forced accuracy stays within 0.04 of the dense model at every budget and is significantly lower only at short budgets. Under severe compression, forcing at 16k recovers only 15--22\% of the loss on Qwen3-4B: RTN-W3 improves from 0.181 to 0.292, Wanda-50\% from 0.427 to 0.541 and GPTQ-W3 from 0.575 to 0.632, against 0.934 for the dense model. Adding Qwen3-8B, R1-Llama-8B and GPQA, the recovered share ranges from 1\% to 43\% (median 20\% over 12 severe combinations; Appendix Table~\ref{tab:robust3}).

\begin{table}[H]
  \centering\small\setlength{\tabcolsep}{2.5pt}
  \adjustbox{max width=\columnwidth}{\begin{tabular}{lrrrrrr}
\toprule
model & natural 1k & forced 1k & natural 4k & forced 4k & natural 16k & forced 16k \\
\midrule
dense & 0.00 & 0.69 & 0.55 & 0.76 & 0.93 & 0.94 \\
RTN-W4 & 0.01 & 0.65 & 0.51 & 0.75 & 0.93 & 0.94 \\
GPTQ-W3 & 0.00 & 0.28 & 0.13 & 0.44 & 0.57 & 0.63 \\
Wanda 50\% & 0.01 & 0.44 & 0.27 & 0.52 & 0.43 & 0.54 \\
RTN-W3 & 0.00 & 0.23 & 0.13 & 0.32 & 0.18 & 0.29 \\
\bottomrule
\end{tabular}
}
  \caption{Natural vs.\ forced accuracy at reasoning budget $b$ (Qwen3-4B, MATH-500). ``Natural'' counts traces that finished within $b$ with a correct answer; ``forced'' closes the model's own reasoning at $b$ and requests the answer. GPTQ variants are calibrated on 512-token sequences; with 2,048 tokens GPTQ-W3 is more accurate, but its non-termination stays above the parent's (Table~\ref{tab:robustmain}).}
  \label{tab:forced}
\end{table}

Under this protocol, most of the severe-compression loss is therefore not recovered by stopping earlier: the model's own reasoning rarely yields the answer when the model is made to commit. Whether the answer was never derived or was derived but cannot be expressed is not separated by this test. The result qualifies the overthinking account of \citet{lotfi2026quantized}. For GPTQ-W3, whose dilation is the largest ($\kappa=1.87$), part of this loss is recovered by more budget: continuing the truncated traces to 32k tokens raises its accuracy to 0.672, more than forcing at 16k (0.632). For the loop-dominated compressors the opposite holds, and forcing helps more than continuing (Wanda-50\%: 0.541 forced at 16k, 0.43 at 32k). Nor does the loop make a previously recoverable answer unrecoverable: over 3,066 looped traces of compressed variants, forcing the answer at the loop onset yields 0.24 correct, against 0.23 when forcing at 16k (Appendix Table~\ref{tab:extend}).

\paragraph{Early exit at loop detection.}
Loops almost never resolve, and forcing the answer at the loop onset is as good as forcing it at the budget, so the tokens spent inside a loop are wasted. We therefore apply the loop criterion of Appendix~\ref{app:loops} causally, every 256 tokens from 3,072 on, and close the reasoning as soon as it holds; the answer then has at most 768 tokens. The policy is evaluated on the recorded traces and fires about 1.8k tokens after the loop onset.

\begin{figure}[H]
  \centering
  \includegraphics[width=\columnwidth]{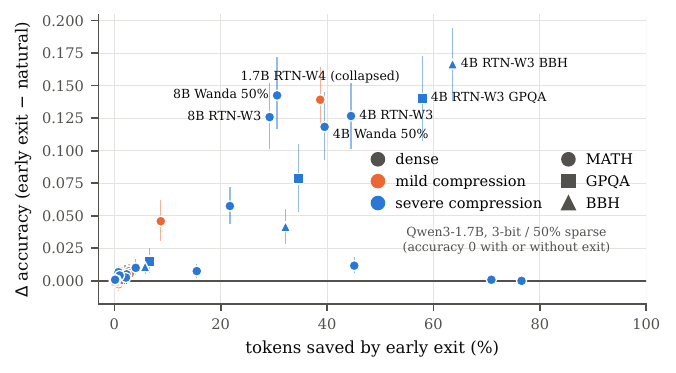}
  \caption{Early exit at loop detection: change in accuracy (95\% bootstrap CI over problems) against the share of generated tokens saved, for every model and variant. No variant shows a significant loss; the gains concentrate in loop-dominated compressors, while dense and mild variants are almost unaffected.}
  \label{fig:earlyexit}
\end{figure}

Over 67 dense and compressed combinations, accuracy never falls significantly, which does not demonstrate equivalence, and it falls by at most 0.003 (Figure~\ref{fig:earlyexit}, Appendix~\ref{app:details}). For Qwen3-4B and 8B with RTN-W3 and Wanda-50\%, it rises by 0.04 to 0.17 with 29--64\% fewer tokens. Most of this gain comes from producing an answer at all: forcing the answer at 16k reaches nearly the same accuracy (0.541 against 0.545 for Wanda-50\% on Qwen3-4B), so what detection adds is the saving. Detection is stable across seven settings.

\paragraph{Decoding alternatives.}
Changes to the sampler also help the looping compressors. On Qwen3-4B with Wanda-50\% (0.43 by default), a repetition penalty of 1.1 reaches 0.59 and temperature 1.0 reaches 0.58, more than early exit (0.545); with RTN-W3 (0.18) they reach 0.29 and 0.25, less than early exit (0.308). Part of the collapse thus depends on the sampler, and none of the settings we tried recovers the dense accuracy (Appendix~\ref{app:interventions}).

\section{Budget curves of compressed models}
\label{sec:budget}

As a descriptive summary of how compression changes the dependence on the budget, we fit $\acc_Q(b)=\alpha\,\acc_D(b/\kappa)$ for each compressed model $Q$ on 24 budgets between 512 and 16,384 tokens (Appendix Table~\ref{tab:alpha} and Appendix~\ref{app:details}). The fit has a median RMSE of 0.007 (maximum 0.025 over 51 variants); a power transform fits the typical variant equally well, so $\kappa$ is a compact parameterization of the budget curve, not a measurement of reasoning speed. Mild compression mainly rescales the budget axis: on MATH, mild variants of Qwen3-4B, 8B and 14B keep $\alpha$ between 0.84 and 1.01 while $\kappa$ ranges from 0.76 to 1.25, which is consistent with opposite reports on whether compressed models reason longer \citep{liu2025quantization,lotfi2026quantized}. Severe compression lowers $\alpha$, down to 0, and its threshold depends on size: Qwen3-1.7B collapses under RTN-W4 ($\alpha=0.50$), whereas Qwen3-14B keeps $\alpha\ge0.84$ at 3 bits. In variants with $\alpha<0.6$ other than GPTQ-W3 on GPQA (57\%), 69--100\% of truncated traces end in loops, which mostly begin late (median onsets 4k--12k tokens, against a dense median length of 3.8k): the compressed model first fails to conclude and then loops.

\section{Negative results}
\label{sec:negative}

Per-token KL and total variation under teacher forcing rank the collapse loss well (Spearman 0.93--0.94 over 23 variants) but do not predict $\kappa$ in the mild regime ($|\rho|\le0.58$), and a performance-difference estimator of the accuracy change \citep{kakade2002approximately} has variance far above the signal. A pre-registered threshold rule (thinking protects compressed models below a token-level total variation of 0.114) failed on held-out data: the sign was right for 9 of 10 points, but the monotonicity criterion failed (Spearman $+0.81$) and Qwen3-14B with RTN-W4 is a counterexample (Appendix~\ref{app:negative}).

\section{Conclusion}
Severe compression of reasoning models fails mostly by not terminating, and neither a doubled budget nor a forced answer repairs most of it. The failure appears with stronger compressors, real kernels and three model families, and the evidence points to where the compressed model starts to repeat, not to a stronger pull of repetition once started. Four practical lessons follow. Compressed reasoners should be evaluated on budget curves and failure modes, not on one accuracy value. Calibration length matters for 3-bit GPTQ, and an FP8 KV cache without calibrated scales compounds weight compression although it leaves the dense model unchanged. Loop detection saves tokens at no measurable cost in accuracy. Since stopping earlier recovers little, remedies should target the reasoning itself, for example training on the model's own trajectories \citep{chen2026onpolicy,zheng2026rightonq}.

\section*{Limitations}
Coverage is uneven: Phi-4-mini-reasoning and R1-Llama-8B are tested only on MATH; GPQA-Diamond, BIG-Bench Hard and code only on Qwen3 (GPQA and BBH under compression only on Qwen3-4B); the budget sweep of the forced answer only on Qwen3-4B (MATH); and Qwen3-32B on 100 MATH problems with two compressors. The failure contrast with smaller dense models does not hold for a small R1-distilled model. Budgets beyond 32k are not tested, and for GPTQ-W3 much of the 16k non-termination resolves by 32k. The severity rule was not registered, and it mislabels several variants.

The odds ratios of the continuation test come from prefixes selected because the compressed model looped from them, which may inflate them; the unselected test confirms the direction but gives smaller effects. The tests compare the models on the same states but do not identify the internal cause, and why GPTQ-W3 fails to conclude is described, not explained.

Compression is simulated in weights; real kernels were checked for AWQ and six llama.cpp formats, but not for our own GPTQ and RTN grids. The main tables use 512-token calibration; all GPTQ variants were re-run with 2,048 tokens, which changes absolute accuracies for Qwen3-4B but none of the conclusions, and each configuration uses one calibration run. The FP8 runs used vLLM's defaults, with a KV cache without calibrated scales; calibrated scales may behave differently. Calibration on reasoning traces \citep{lucas2025rac} is not studied. Most results use one sampler, although temperature and repetition penalties change the looping compressors. Weight memory is computed rather than measured and excludes the KV cache. Early exit uses recorded traces and one untuned setting. Per-variant intervals are not corrected for multiple comparisons; only the counts stated as Holm-corrected are. A writer--reader swap, available from the author, showed an asymmetry that smaller dense models share and is not used here. The study used about 410 H100 GPU-hours.

\section*{Ethical considerations}
This paper studies how compression of reasoning language models changes their failure modes and proposes no new model or training method. Its main practical consequence is to make compressed deployments more efficient and their failures easier to detect: evaluating compressed models only by accuracy can hide that they waste computation on reasoning that never terminates. We see no specific negative societal consequences beyond those of making language models cheaper to deploy. All models and datasets are publicly released for research use and were used according to their licenses; the datasets contain no personal information. We used Claude (Anthropic), a large language model, to assist with writing analysis code and with revising the writing; the author designed the study, verified all results and takes full responsibility for the content.

\bibliography{references}

\appendix

\section{Methods}
\label{app:details}

\begin{figure*}[t]
  \centering
  \includegraphics[width=\textwidth]{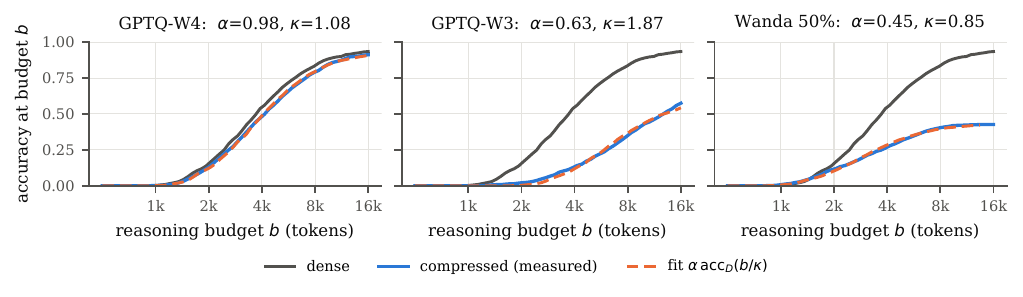}
  \caption{Accuracy as a function of the reasoning budget for the dense Qwen3-4B and three compressed variants on MATH-500. The two-parameter fit $\alpha\,\acc_D(b/\kappa)$ (dashed) tracks the measured curve. Mild compression mainly rescales the time axis ($\kappa$); severe compression also scales it down ($\alpha$).}
  \label{fig:budget}
\end{figure*}

\begin{table*}[t]
  \centering\small\setlength{\tabcolsep}{3pt}
  \adjustbox{max width=0.75\linewidth}{\begin{tabular}{llrlllr}
\toprule
model & task & n & $\alpha$ (mild) & $\kappa$ (mild) & $\alpha$ (severe) & max RMSE \\
\midrule
Qwen3-1.7B & MATH & 7 & 0.50--1.01 & 0.89--1.47 & 0.00--0.08 & 0.014 \\
Qwen3-4B & MATH & 11 & 0.92--1.00 & 0.91--1.25 & 0.19--0.85 & 0.017 \\
Qwen3-8B & MATH & 11 & 0.84--1.01 & 0.96--1.24 & 0.22--0.98 & 0.014 \\
Qwen3-14B & MATH & 5 & 0.88--0.99 & 0.76--0.95 & 0.84--0.90 & 0.025 \\
Qwen3-4B & GPQA & 8 & 0.89--1.05 & 1.00--1.14 & 0.12--0.57 & 0.013 \\
R1-Llama-8B & MATH & 5 & 1.07--1.11 & 0.95--0.97 & 0.24--0.92 & 0.015 \\
Qwen3-4B & BBH & 4 & 0.94--0.94 & 1.10--1.10 & 0.10--0.87 & 0.024 \\
\bottomrule
\end{tabular}
}
  \caption{Ranges of $\alpha$ and $\kappa$ by regime and maximum fit error per model and task. Per-variant values with bootstrap intervals are available from the author. GPTQ variants are calibrated on 512-token sequences; with 2,048 tokens GPTQ-W3 is more accurate, but its non-termination stays above the parent's (Table~\ref{tab:robustmain}).}
  \label{tab:alpha}
\end{table*}

\begin{table*}[t]
  \centering\scriptsize\setlength{\tabcolsep}{3pt}
  \adjustbox{max width=\linewidth}{\begin{tabular}{lllrrrrrr}
\toprule
task & model & compressor & $\acc$ 16k & $\acc$ 32k & non-term. 16k & non-term. 32k & loops/cut & forced onset / 16k \\
\midrule
MATH & Qwen3-0.6B & dense & 0.735 & 0.750 & 0.085 & 0.010 & 0.07 & -- \\
MATH & Qwen3-1.7B & dense & 0.892 & 0.910 & 0.053 & 0.009 & 0.05 & -- \\
MATH & Qwen3-1.7B & GPTQ-W4 & 0.750 & 0.803 & 0.163 & 0.049 & 0.13 & 0.27 / 0.27 \\
MATH & Qwen3-1.7B & Wanda 30\% & 0.736 & 0.767 & 0.157 & 0.068 & 0.22 & 0.27 / 0.34 \\
MATH & Qwen3-4B & dense & 0.934 & 0.961 & 0.045 & 0.005 & 0.02 & -- \\
MATH & Qwen3-4B & RTN-W4 (per-ch.) & 0.867 & 0.886 & 0.076 & 0.010 & 0.08 & -- \\
MATH & Qwen3-4B & GPTQ-W3 & 0.575 & 0.672 & 0.380 & 0.223 & 0.05 & 0.32 / 0.28 \\
MATH & Qwen3-4B & Wanda 50\% & 0.427 & 0.427 & 0.509 & 0.508 & 0.97 & 0.24 / 0.24 \\
MATH & Qwen3-4B & RTN-W3 & 0.181 & 0.185 & 0.774 & 0.748 & 0.92 & 0.18 / 0.16 \\
MATH & Qwen3-8B & dense & 0.947 & 0.962 & 0.034 & 0.007 & 0.05 & -- \\
MATH & Qwen3-8B & GPTQ-W3 & 0.797 & 0.863 & 0.172 & 0.068 & 0.02 & -- \\
MATH & Qwen3-8B & Wanda 50\% & 0.504 & 0.509 & 0.465 & 0.457 & 0.86 & 0.34 / 0.34 \\
MATH & Qwen3-14B & Wanda 50\% & 0.835 & 0.870 & 0.130 & 0.078 & 0.30 & 0.34 / 0.34 \\
MATH & R1-Llama-8B & dense & 0.804 & 0.815 & 0.037 & 0.004 & 0.07 & -- \\
MATH & R1-Llama-8B & GPTQ-W3 & 0.754 & 0.776 & 0.100 & 0.045 & 0.23 & 0.19 / 0.15 \\
MATH & R1-Llama-8B & Wanda 50\% & 0.546 & 0.546 & 0.303 & 0.302 & 0.84 & 0.21 / 0.22 \\
MATH & R1-Qwen-1.5B & dense & 0.833 & 0.841 & 0.072 & 0.027 & 0.09 & -- \\
GPQA & Qwen3-0.6B & dense & 0.239 & 0.250 & 0.040 & 0.011 & 0.28 & -- \\
GPQA & Qwen3-4B & dense & 0.515 & 0.549 & 0.083 & 0.011 & 0.08 & -- \\
GPQA & Qwen3-4B & GPTQ-W3 & 0.236 & 0.247 & 0.258 & 0.221 & 0.58 & 0.13 / 0.10 \\
GPQA & Qwen3-4B & Wanda 50\% & 0.144 & 0.144 & 0.477 & 0.477 & 0.97 & 0.21 / 0.18 \\
BBH & Qwen3-4B & GPTQ-W3 & 0.783 & 0.787 & 0.042 & 0.033 & 0.64 & 0.38 / 0.28 \\
BBH & Qwen3-4B & Wanda 50\% & 0.689 & 0.689 & 0.121 & 0.121 & 0.99 & 0.42 / 0.34 \\
\bottomrule
\end{tabular}
}
  \caption{Truncated traces continued from 16k to 32k tokens by the same model and sampler. Accuracy and non-terminating share of all traces at 16k (measured) and 32k (estimated: all long traces without a loop are extended, loops are subsampled to at most 200 and reweighted). ``loops/cut'' is the share of 16k-truncated traces that are loops. The last column gives the accuracy of a forced answer on looped traces, closing the reasoning at the loop onset versus at 16k (shown when at least 10 loops).}
  \label{tab:extend}
\end{table*}

\begin{table*}[t]
  \centering\scriptsize\setlength{\tabcolsep}{3pt}
  \adjustbox{max width=\linewidth}{{\renewcommand{\arraystretch}{1.12}
\begin{tabular}{llrrlll}
\toprule
model & task & $\acc$ (16k) & trunc. & non-term./err. & loop/err. & long/err. \\
\midrule
Qwen3-4B + RTN-W3 & GPQA & 0.067 & 0.784 & 0.84 {\scriptsize [0.80, 0.88]} & 0.81 {\scriptsize [0.78, 0.85]} & 0.03 {\scriptsize [0.02, 0.04]} \\
Qwen3-4B + Wanda 50\% & GPQA & 0.144 & 0.477 & 0.56 {\scriptsize [0.49, 0.62]} & 0.54 {\scriptsize [0.48, 0.60]} & 0.02 {\scriptsize [0.01, 0.03]} \\
Qwen3-4B + GPTQ-W3 & GPQA & 0.236 & 0.258 & 0.34 {\scriptsize [0.28, 0.40]} & 0.19 {\scriptsize [0.15, 0.24]} & 0.14 {\scriptsize [0.10, 0.19]} \\
Qwen3-0.6B (dense) & GPQA & 0.239 & 0.040 & 0.05 {\scriptsize [0.03, 0.08]} & 0.01 {\scriptsize [0.01, 0.03]} & 0.04 {\scriptsize [0.02, 0.06]} \\
Qwen3-1.7B (dense) & GPQA & 0.321 & 0.105 & 0.16 {\scriptsize [0.11, 0.20]} & 0.01 {\scriptsize [0.00, 0.01]} & 0.15 {\scriptsize [0.10, 0.20]} \\
Qwen3-4B + RTN-W4 & GPQA & 0.441 & 0.067 & 0.12 {\scriptsize [0.07, 0.17]} & 0.01 {\scriptsize [0.00, 0.03]} & 0.11 {\scriptsize [0.06, 0.16]} \\
Qwen3-4B + Wanda 30\% & GPQA & 0.455 & 0.095 & 0.17 {\scriptsize [0.12, 0.24]} & 0.02 {\scriptsize [0.01, 0.05]} & 0.15 {\scriptsize [0.10, 0.21]} \\
Qwen3-4B + AWQ-W4 & GPQA & 0.481 & 0.078 & 0.15 {\scriptsize [0.10, 0.21]} & 0.02 {\scriptsize [0.00, 0.04]} & 0.13 {\scriptsize [0.08, 0.19]} \\
Qwen3-4B + GPTQ-W4 & GPQA & 0.484 & 0.080 & 0.15 {\scriptsize [0.10, 0.21]} & 0.01 {\scriptsize [0.00, 0.02]} & 0.14 {\scriptsize [0.10, 0.20]} \\
Qwen3-4B (dense) & GPQA & 0.515 & 0.083 & 0.17 {\scriptsize [0.11, 0.23]} & 0.01 {\scriptsize [0.00, 0.03]} & 0.16 {\scriptsize [0.10, 0.22]} \\
Qwen3-4B + RTN-W8 & GPQA & 0.516 & 0.072 & 0.15 {\scriptsize [0.10, 0.21]} & 0.02 {\scriptsize [0.00, 0.04]} & 0.13 {\scriptsize [0.08, 0.18]} \\
Qwen3-4B + RTN-W3 & BBH & 0.093 & 0.775 & 0.86 {\scriptsize [0.82, 0.88]} & 0.81 {\scriptsize [0.78, 0.84]} & 0.04 {\scriptsize [0.03, 0.05]} \\
Qwen3-0.6B (dense) & BBH & 0.551 & 0.001 & 0.00 {\scriptsize [0.00, 0.01]} & 0.00 {\scriptsize [0.00, 0.00]} & 0.00 {\scriptsize [0.00, 0.01]} \\
Qwen3-4B + Wanda 50\% & BBH & 0.689 & 0.121 & 0.39 {\scriptsize [0.32, 0.46]} & 0.39 {\scriptsize [0.31, 0.46]} & 0.01 {\scriptsize [0.00, 0.01]} \\
Qwen3-1.7B (dense) & BBH & 0.758 & 0.003 & 0.01 {\scriptsize [0.00, 0.02]} & 0.00 {\scriptsize [0.00, 0.00]} & 0.01 {\scriptsize [0.00, 0.02]} \\
Qwen3-4B + GPTQ-W3 & BBH & 0.783 & 0.042 & 0.19 {\scriptsize [0.13, 0.26]} & 0.12 {\scriptsize [0.08, 0.17]} & 0.07 {\scriptsize [0.03, 0.12]} \\
Qwen3-4B + RTN-W4 & BBH & 0.828 & 0.003 & 0.01 {\scriptsize [0.00, 0.03]} & 0.00 {\scriptsize [0.00, 0.02]} & 0.01 {\scriptsize [0.00, 0.03]} \\
Qwen3-4B (dense) & BBH & 0.878 & 0.001 & 0.01 {\scriptsize [0.00, 0.02]} & 0.00 {\scriptsize [0.00, 0.00]} & 0.01 {\scriptsize [0.00, 0.02]} \\
R1-Llama-8B + RTN-W3 & MATH & 0.193 & 0.223 & 0.27 {\scriptsize [0.24, 0.31]} & 0.21 {\scriptsize [0.18, 0.24]} & 0.06 {\scriptsize [0.05, 0.08]} \\
R1-Llama-8B + Wanda 50\% & MATH & 0.546 & 0.303 & 0.67 {\scriptsize [0.62, 0.72]} & 0.56 {\scriptsize [0.51, 0.60]} & 0.11 {\scriptsize [0.08, 0.14]} \\
R1-Llama-8B + GPTQ-W3 & MATH & 0.754 & 0.100 & 0.41 {\scriptsize [0.34, 0.48]} & 0.09 {\scriptsize [0.05, 0.13]} & 0.32 {\scriptsize [0.24, 0.39]} \\
R1-Llama-8B (dense) & MATH & 0.804 & 0.037 & 0.19 {\scriptsize [0.12, 0.26]} & 0.01 {\scriptsize [0.00, 0.03]} & 0.17 {\scriptsize [0.11, 0.25]} \\
R1-Qwen-1.5B (dense) & MATH & 0.833 & 0.072 & 0.43 {\scriptsize [0.35, 0.52]} & 0.04 {\scriptsize [0.02, 0.07]} & 0.39 {\scriptsize [0.31, 0.48]} \\
R1-Llama-8B + RTN-W4 & MATH & 0.868 & 0.040 & 0.30 {\scriptsize [0.22, 0.39]} & 0.05 {\scriptsize [0.02, 0.09]} & 0.25 {\scriptsize [0.17, 0.34]} \\
R1-Llama-8B + GPTQ-W4 & MATH & 0.887 & 0.037 & 0.33 {\scriptsize [0.23, 0.43]} & 0.05 {\scriptsize [0.02, 0.09]} & 0.28 {\scriptsize [0.19, 0.37]} \\
\bottomrule
\end{tabular}

}
}
  \caption{How models fail on GPQA-Diamond and BIG-Bench Hard (Qwen3) and on MATH-500 (R1-Distill family), 16k budget, sorted by accuracy within each block. Columns as in Table~\ref{tab:failure}. R1-Qwen-1.5B is DeepSeek-R1-Distill-Qwen-1.5B, a dense model distilled from the same teacher as R1-Llama-8B. GPTQ variants are calibrated on 512-token sequences; with 2,048 tokens GPTQ-W3 is more accurate, but its non-termination stays above the parent's (Table~\ref{tab:robustmain}).}
  \label{tab:failuremore}
\end{table*}

\begin{table*}[t]
  \centering\scriptsize\setlength{\tabcolsep}{3pt}
  \adjustbox{max width=\linewidth}{{\renewcommand{\arraystretch}{1.12}
\begin{tabular}{lllrrlll}
\toprule
model & task & compressor & $\acc$ parent & $\acc_Q$ & $\Delta$ non-term. & $\Delta$ wrong-term. & $\Delta$ non-term./err. \\
\midrule
Qwen3-1.7B & MATH & GPTQ-W3 & 0.892 & 0.072 & +0.460 {\scriptsize [+0.417, +0.499]} & +0.360 {\scriptsize [+0.320, +0.398]} & +0.061 {\scriptsize [-0.077, +0.195]} \\
 &  & GPTQ-W4 & 0.892 & 0.750 & +0.110 {\scriptsize [+0.081, +0.141]} & +0.032 {\scriptsize [+0.011, +0.055]} & +0.161 {\scriptsize [+0.045, +0.278]} \\
 &  & RTN-W3 & 0.892 & 0.000 & +0.827 {\scriptsize [+0.790, +0.862]} & +0.065 {\scriptsize [+0.031, +0.099]} & +0.388 {\scriptsize [+0.260, +0.519]} \\
 &  & RTN-W4 & 0.892 & 0.425 & +0.468 {\scriptsize [+0.425, +0.509]} & -0.001 {\scriptsize [-0.027, +0.025]} & +0.413 {\scriptsize [+0.285, +0.539]} \\
 &  & RTN-W8 & 0.892 & 0.896 & +0.002 {\scriptsize [-0.009, +0.014]} & -0.007 {\scriptsize [-0.017, +0.003]} & +0.044 {\scriptsize [-0.034, +0.119]} \\
 &  & Wanda 30\% & 0.892 & 0.736 & +0.103 {\scriptsize [+0.078, +0.130]} & +0.052 {\scriptsize [+0.033, +0.073]} & +0.101 {\scriptsize [+0.000, +0.205]} \\
 &  & Wanda 50\% & 0.892 & 0.000 & +0.946 {\scriptsize [+0.925, +0.964]} & -0.054 {\scriptsize [-0.076, -0.036]} & +0.507 {\scriptsize [+0.378, +0.630]} \\
Qwen3-4B & MATH & AWQ-W4 & 0.934 & 0.929 & -0.007 {\scriptsize [-0.017, +0.003]} & +0.012 {\scriptsize [+0.002, +0.021]} & -0.142 {\scriptsize [-0.250, -0.047]} \\
 &  & GPTQ-W3 & 0.934 & 0.575 & +0.335 {\scriptsize [+0.288, +0.381]} & +0.024 {\scriptsize [+0.005, +0.042]} & +0.211 {\scriptsize [+0.061, +0.373]} \\
 &  & GPTQ-W3 (g64) & 0.934 & 0.816 & +0.097 {\scriptsize [+0.070, +0.124]} & +0.021 {\scriptsize [+0.007, +0.037]} & +0.090 {\scriptsize [-0.047, +0.234]} \\
 &  & GPTQ-W4 & 0.934 & 0.912 & +0.013 {\scriptsize [+0.002, +0.027]} & +0.009 {\scriptsize [+0.000, +0.020]} & -0.023 {\scriptsize [-0.140, +0.090]} \\
 &  & RTN-W3 & 0.934 & 0.181 & +0.729 {\scriptsize [+0.693, +0.767]} & +0.024 {\scriptsize [+0.005, +0.043]} & +0.262 {\scriptsize [+0.108, +0.426]} \\
 &  & RTN-W4 (per-ch.) & 0.934 & 0.867 & +0.031 {\scriptsize [+0.010, +0.052]} & +0.037 {\scriptsize [+0.021, +0.053]} & -0.115 {\scriptsize [-0.251, +0.036]} \\
 &  & RTN-W4 & 0.934 & 0.934 & -0.008 {\scriptsize [-0.022, +0.006]} & +0.008 {\scriptsize [+0.000, +0.018]} & -0.127 {\scriptsize [-0.263, +0.008]} \\
 &  & RTN-W8 & 0.934 & 0.943 & -0.007 {\scriptsize [-0.018, +0.002]} & -0.001 {\scriptsize [-0.009, +0.008]} & -0.031 {\scriptsize [-0.149, +0.086]} \\
 &  & Wanda 30\% & 0.934 & 0.925 & -0.001 {\scriptsize [-0.012, +0.011]} & +0.010 {\scriptsize [+0.001, +0.021]} & -0.095 {\scriptsize [-0.214, +0.011]} \\
 &  & Wanda 40\% & 0.934 & 0.893 & +0.023 {\scriptsize [+0.007, +0.041]} & +0.017 {\scriptsize [+0.004, +0.032]} & -0.043 {\scriptsize [-0.176, +0.087]} \\
 &  & Wanda 50\% & 0.934 & 0.427 & +0.464 {\scriptsize [+0.418, +0.511]} & +0.043 {\scriptsize [+0.022, +0.067]} & +0.205 {\scriptsize [+0.058, +0.369]} \\
Qwen3-8B & MATH & AWQ-W4 & 0.947 & 0.948 & +0.001 {\scriptsize [-0.007, +0.010]} & -0.002 {\scriptsize [-0.007, +0.002]} & +0.026 {\scriptsize [-0.058, +0.127]} \\
 &  & GPTQ-W3 & 0.947 & 0.797 & +0.138 {\scriptsize [+0.107, +0.168]} & +0.013 {\scriptsize [+0.001, +0.025]} & +0.204 {\scriptsize [+0.057, +0.359]} \\
 &  & GPTQ-W3 (g64) & 0.947 & 0.859 & +0.078 {\scriptsize [+0.056, +0.102]} & +0.009 {\scriptsize [-0.004, +0.023]} & +0.158 {\scriptsize [+0.016, +0.311]} \\
 &  & GPTQ-W4 & 0.947 & 0.919 & +0.025 {\scriptsize [+0.012, +0.039]} & +0.003 {\scriptsize [-0.005, +0.010]} & +0.091 {\scriptsize [-0.013, +0.193]} \\
 &  & RTN-W3 & 0.947 & 0.223 & +0.681 {\scriptsize [+0.646, +0.713]} & +0.043 {\scriptsize [+0.023, +0.061]} & +0.280 {\scriptsize [+0.113, +0.452]} \\
 &  & RTN-W4 (per-ch.) & 0.947 & 0.786 & +0.136 {\scriptsize [+0.108, +0.165]} & +0.025 {\scriptsize [+0.010, +0.040]} & +0.153 {\scriptsize [-0.005, +0.319]} \\
 &  & RTN-W4 & 0.947 & 0.922 & +0.023 {\scriptsize [+0.012, +0.037]} & +0.002 {\scriptsize [-0.010, +0.013]} & +0.093 {\scriptsize [-0.051, +0.242]} \\
 &  & RTN-W8 & 0.947 & 0.940 & +0.007 {\scriptsize [-0.002, +0.016]} & +0.000 {\scriptsize [-0.008, +0.008]} & +0.040 {\scriptsize [-0.085, +0.171]} \\
 &  & Wanda 30\% & 0.947 & 0.932 & +0.013 {\scriptsize [+0.003, +0.024]} & +0.001 {\scriptsize [-0.007, +0.009]} & +0.063 {\scriptsize [-0.053, +0.173]} \\
 &  & Wanda 40\% & 0.947 & 0.882 & +0.059 {\scriptsize [+0.040, +0.078]} & +0.005 {\scriptsize [-0.005, +0.015]} & +0.154 {\scriptsize [+0.019, +0.283]} \\
 &  & Wanda 50\% & 0.947 & 0.504 & +0.431 {\scriptsize [+0.384, +0.476]} & +0.012 {\scriptsize [-0.004, +0.029]} & +0.297 {\scriptsize [+0.144, +0.460]} \\
Qwen3-14B & MATH & GPTQ-W3 & 0.953 & 0.889 & +0.046 {\scriptsize [+0.028, +0.066]} & +0.018 {\scriptsize [+0.005, +0.032]} & +0.103 {\scriptsize [-0.052, +0.270]} \\
 &  & GPTQ-W4 & 0.953 & 0.945 & +0.003 {\scriptsize [-0.004, +0.011]} & +0.004 {\scriptsize [-0.003, +0.013]} & -0.014 {\scriptsize [-0.121, +0.103]} \\
 &  & RTN-W4 & 0.953 & 0.853 & -0.004 {\scriptsize [-0.014, +0.005]} & +0.104 {\scriptsize [+0.084, +0.124]} & -0.397 {\scriptsize [-0.566, -0.221]} \\
 &  & Wanda 30\% & 0.953 & 0.945 & +0.013 {\scriptsize [+0.004, +0.024]} & -0.006 {\scriptsize [-0.013, +0.000]} & +0.168 {\scriptsize [+0.063, +0.302]} \\
 &  & Wanda 50\% & 0.953 & 0.835 & +0.104 {\scriptsize [+0.080, +0.131]} & +0.013 {\scriptsize [-0.001, +0.029]} & +0.244 {\scriptsize [+0.074, +0.422]} \\
Qwen3-4B & GPQA & AWQ-W4 & 0.515 & 0.481 & -0.005 {\scriptsize [-0.025, +0.015]} & +0.039 {\scriptsize [+0.004, +0.076]} & -0.021 {\scriptsize [-0.061, +0.017]} \\
 &  & GPTQ-W3 & 0.515 & 0.236 & +0.174 {\scriptsize [+0.128, +0.220]} & +0.105 {\scriptsize [+0.043, +0.167]} & +0.165 {\scriptsize [+0.100, +0.229]} \\
 &  & GPTQ-W4 & 0.515 & 0.484 & -0.004 {\scriptsize [-0.023, +0.014]} & +0.035 {\scriptsize [-0.004, +0.072]} & -0.018 {\scriptsize [-0.055, +0.019]} \\
 &  & RTN-W3 & 0.515 & 0.067 & +0.701 {\scriptsize [+0.654, +0.749]} & -0.253 {\scriptsize [-0.312, -0.191]} & +0.668 {\scriptsize [+0.604, +0.731]} \\
 &  & RTN-W4 & 0.515 & 0.441 & -0.016 {\scriptsize [-0.045, +0.011]} & +0.091 {\scriptsize [+0.049, +0.136]} & -0.052 {\scriptsize [-0.106, -0.004]} \\
 &  & RTN-W8 & 0.515 & 0.516 & -0.011 {\scriptsize [-0.027, +0.003]} & +0.010 {\scriptsize [-0.015, +0.035]} & -0.023 {\scriptsize [-0.055, +0.004]} \\
 &  & Wanda 30\% & 0.515 & 0.455 & +0.011 {\scriptsize [-0.011, +0.033]} & +0.049 {\scriptsize [+0.018, +0.085]} & +0.002 {\scriptsize [-0.039, +0.039]} \\
 &  & Wanda 50\% & 0.515 & 0.144 & +0.394 {\scriptsize [+0.340, +0.452]} & -0.023 {\scriptsize [-0.082, +0.038]} & +0.386 {\scriptsize [+0.318, +0.453]} \\
 & BBH & GPTQ-W3 & 0.878 & 0.783 & +0.041 {\scriptsize [+0.027, +0.056]} & +0.054 {\scriptsize [+0.024, +0.083]} & +0.185 {\scriptsize [+0.123, +0.253]} \\
 &  & RTN-W3 & 0.878 & 0.093 & +0.774 {\scriptsize [+0.741, +0.805]} & +0.011 {\scriptsize [-0.025, +0.044]} & +0.848 {\scriptsize [+0.815, +0.879]} \\
 &  & RTN-W4 & 0.878 & 0.828 & +0.002 {\scriptsize [+0.000, +0.004]} & +0.049 {\scriptsize [+0.026, +0.075]} & +0.008 {\scriptsize [-0.004, +0.024]} \\
 &  & Wanda 50\% & 0.878 & 0.689 & +0.120 {\scriptsize [+0.093, +0.147]} & +0.069 {\scriptsize [+0.031, +0.105]} & +0.382 {\scriptsize [+0.311, +0.452]} \\
R1-Llama-8B & MATH & GPTQ-W3 & 0.804 & 0.754 & +0.063 {\scriptsize [+0.043, +0.085]} & -0.013 {\scriptsize [-0.052, +0.026]} & +0.220 {\scriptsize [+0.138, +0.294]} \\
 &  & GPTQ-W4 & 0.804 & 0.887 & +0.001 {\scriptsize [-0.010, +0.012]} & -0.083 {\scriptsize [-0.120, -0.048]} & +0.144 {\scriptsize [+0.057, +0.233]} \\
 &  & RTN-W3 & 0.804 & 0.193 & +0.186 {\scriptsize [+0.156, +0.216]} & +0.426 {\scriptsize [+0.378, +0.472]} & +0.088 {\scriptsize [+0.013, +0.158]} \\
 &  & RTN-W4 & 0.804 & 0.868 & +0.003 {\scriptsize [-0.008, +0.017]} & -0.068 {\scriptsize [-0.107, -0.030]} & +0.117 {\scriptsize [+0.038, +0.199]} \\
 &  & Wanda 50\% & 0.804 & 0.546 & +0.267 {\scriptsize [+0.233, +0.302]} & -0.008 {\scriptsize [-0.048, +0.031]} & +0.481 {\scriptsize [+0.402, +0.549]} \\
\bottomrule
\end{tabular}

}
}
  \caption{Effect of compression on how a model fails, relative to its own parent (compressed $-$ parent, 16k budget, paired 95\% bootstrap CIs over problems): change in the share of all traces that do not terminate, in the share that terminate with a wrong answer, and in the non-terminating share of errors. GPTQ variants are calibrated on 512-token sequences; with 2,048 tokens GPTQ-W3 is more accurate, but its non-termination stays above the parent's (Table~\ref{tab:robustmain}).}
  \label{tab:failurepaired}
\end{table*}

\begin{table*}[t]
  \centering\small
  \adjustbox{max width=\linewidth}{{\renewcommand{\arraystretch}{1.12}
\begin{tabular}{lllrrrrrl}
\toprule
task & model & compressor & acc. & $\alpha$ & $\kappa$ & non-term. & non-term./err. & $\Delta$ non-term.\ vs.\ parent \\
\midrule
HumanEval & Qwen3-4B & dense & 0.944 & -- & -- & 0.018 & 0.32 &  \\
 &  & RTN-W4 & 0.930 & 0.98 & 1.03 & 0.020 & 0.28 & +0.002 {\scriptsize [-0.009, +0.012]} \\
 &  & GPTQ-W4 & 0.915 & 0.96 & 1.10 & 0.026 & 0.30 & +0.008 {\scriptsize [-0.008, +0.026]} \\
 &  & GPTQ-W3 & 0.387 & 0.42 & 2.24 & 0.559 & 0.91 & +0.541 {\scriptsize [+0.480, +0.598]} \\
 &  & RTN-W3 & 0.030 & 0.03 & -- & 0.954 & 0.98 & +0.936 {\scriptsize [+0.910, +0.959]} \\
 &  & Wanda 50\% & 0.133 & 0.15 & -- & 0.863 & 0.99 & +0.845 {\scriptsize [+0.800, +0.886]} \\
\midrule
HumanEval & Qwen3-8B & dense & 0.922 & -- & -- & 0.024 & 0.31 &  \\
 &  & GPTQ-W3 & 0.848 & 0.90 & 1.52 & 0.084 & 0.55 & +0.059 {\scriptsize [+0.029, +0.091]} \\
 &  & Wanda 50\% & 0.445 & 0.48 & 1.08 & 0.529 & 0.95 & +0.505 {\scriptsize [+0.441, +0.564]} \\
\midrule
MATH & Phi-4-mini-reasoning & dense & 0.922 & -- & -- & 0.029 & 0.38 &  \\
 &  & RTN-W4 & 0.758 & 0.82 & 1.04 & 0.106 & 0.44 & +0.077 {\scriptsize [+0.057, +0.098]} \\
 &  & GPTQ-W4 & 0.839 & 0.90 & 0.89 & 0.043 & 0.27 & +0.014 {\scriptsize [+0.003, +0.027]} \\
 &  & GPTQ-W3 & 0.032 & 0.04 & -- & 0.601 & 0.62 & +0.572 {\scriptsize [+0.530, +0.612]} \\
 &  & RTN-W3 & 0.000 & 0.00 & -- & 0.969 & 0.97 & +0.940 {\scriptsize [+0.920, +0.957]} \\
 &  & Wanda 50\% & 0.000 & 0.00 & -- & 0.716 & 0.72 & +0.687 {\scriptsize [+0.644, +0.728]} \\
\midrule
LiveCodeBench & Qwen3-4B & dense & 0.411 & -- & -- & 0.469 & 0.80 &  \\
 &  & RTN-W4 & 0.354 & 0.87 & 1.02 & 0.396 & 0.61 & -0.073 {\scriptsize [-0.124, -0.020]} \\
 &  & GPTQ-W4 & 0.353 & 0.83 & 0.98 & 0.517 & 0.80 & +0.049 {\scriptsize [+0.009, +0.089]} \\
 &  & GPTQ-W3 & 0.091 & 0.35 & 2.46 & 0.866 & 0.95 & +0.397 {\scriptsize [+0.336, +0.463]} \\
 &  & RTN-W3 & 0.000 & 0.00 & -- & 1.000 & 1.00 & +0.531 {\scriptsize [+0.467, +0.600]} \\
 &  & Wanda 50\% & 0.010 & 0.02 & -- & 0.990 & 1.00 & +0.521 {\scriptsize [+0.457, +0.589]} \\
\midrule
LiveCodeBench & Qwen3-8B & dense & 0.420 & -- & -- & 0.467 & 0.81 &  \\
 &  & GPTQ-W3 & 0.220 & 0.52 & 1.05 & 0.704 & 0.90 & +0.237 {\scriptsize [+0.179, +0.301]} \\
 &  & Wanda 50\% & 0.071 & 0.17 & -- & 0.914 & 0.98 & +0.447 {\scriptsize [+0.381, +0.514]} \\
\midrule
MATH & R1-Llama-8B & dense & 0.804 & -- & -- & 0.037 & 0.19 &  \\
 &  & SparseGPT 50\% & 0.562 & 0.69 & 0.86 & 0.294 & 0.67 & +0.258 {\scriptsize [+0.225, +0.292]} \\
 &  & GPTQ-W3 rot. & 0.808 & 1.01 & 1.20 & 0.070 & 0.37 & +0.033 {\scriptsize [+0.018, +0.050]} \\
\midrule
MATH & Phi-4-mini-reasoning & dense & 0.922 & -- & -- & 0.029 & 0.38 &  \\
 &  & SparseGPT 50\% & 0.000 & 0.00 & -- & 0.615 & 0.61 & +0.586 {\scriptsize [+0.552, +0.621]} \\
 &  & GPTQ-W3 rot. & 0.069 & 0.08 & -- & 0.725 & 0.78 & +0.696 {\scriptsize [+0.658, +0.734]} \\
\midrule
GPQA & Qwen3-4B & dense & 0.515 & -- & -- & 0.083 & 0.17 &  \\
 &  & SparseGPT 50\% & 0.069 & 0.12 & -- & 0.729 & 0.78 & +0.645 {\scriptsize [+0.596, +0.691]} \\
 &  & GPTQ-W3 rot. & 0.376 & 0.78 & 1.12 & 0.042 & 0.07 & -0.042 {\scriptsize [-0.074, -0.009]} \\
\midrule
HumanEval & Qwen3-4B & dense & 0.944 & -- & -- & 0.018 & 0.32 &  \\
 &  & SparseGPT 50\% & 0.104 & 0.11 & -- & 0.785 & 0.88 & +0.767 {\scriptsize [+0.723, +0.812]} \\
 &  & GPTQ-W3 rot. & 0.800 & 0.88 & 1.98 & 0.127 & 0.63 & +0.108 {\scriptsize [+0.073, +0.143]} \\
\bottomrule
\end{tabular}

}
}
  \caption{Code (HumanEval, LiveCodeBench), a third model family (Phi-4-mini-reasoning, MATH-500) and SparseGPT-50\% and rotated GPTQ-W3 outside Qwen3 MATH (four samples, 16k): accuracy, $\alpha$, $\kappa$ (when $\alpha\ge0.3$), non-terminating share of traces and of errors, and paired change in non-termination against the dense parent (95\% CI over problems).}
  \label{tab:extfailure}
\end{table*}

\begin{table*}[t]
  \centering\scriptsize\setlength{\tabcolsep}{3pt}
  \adjustbox{max width=\linewidth}{\begin{tabular}{lllrrrrl}
\toprule
task & dense & compressed & $\acc$ smaller & $\acc_Q$ & non-term./err. (dense) & non-term./err. (compr.) & difference \\
\midrule
MATH & Qwen3-0.6B & Qwen3-1.7B + GPTQ-W4 & 0.735 & 0.750 & 0.321 & 0.653 & +0.333 [+0.248, +0.414] \\
MATH & Qwen3-0.6B & Qwen3-1.7B + Wanda 30\% & 0.735 & 0.736 & 0.321 & 0.593 & +0.272 [+0.200, +0.353] \\
MATH & Qwen3-1.7B & Qwen3-1.7B + RTN-W8 & 0.892 & 0.896 & 0.492 & 0.536 & +0.044 [-0.032, +0.122] \\
MATH & Qwen3-1.7B & Qwen3-14B + GPTQ-W3 & 0.892 & 0.889 & 0.492 & 0.647 & +0.154 [+0.036, +0.280] \\
MATH & Qwen3-1.7B & Qwen3-4B + GPTQ-W4 & 0.892 & 0.912 & 0.492 & 0.660 & +0.168 [+0.024, +0.309] \\
MATH & Qwen3-1.7B & Qwen3-4B + RTN-W4 (per-ch.) & 0.892 & 0.867 & 0.492 & 0.569 & +0.076 [-0.047, +0.193] \\
MATH & Qwen3-1.7B & Qwen3-4B + Wanda 40\% & 0.892 & 0.893 & 0.492 & 0.641 & +0.148 [+0.014, +0.281] \\
MATH & Qwen3-1.7B & Qwen3-8B + GPTQ-W4 & 0.892 & 0.919 & 0.492 & 0.732 & +0.240 [+0.093, +0.393] \\
MATH & Qwen3-1.7B & Qwen3-8B + RTN-W4 & 0.892 & 0.922 & 0.492 & 0.734 & +0.242 [+0.089, +0.394] \\
MATH & Qwen3-1.7B & Qwen3-8B + Wanda 40\% & 0.892 & 0.882 & 0.492 & 0.794 & +0.302 [+0.184, +0.423] \\
MATH & Qwen3-4B & Qwen3-14B + GPTQ-W4 & 0.934 & 0.945 & 0.684 & 0.530 & -0.153 [-0.301, -0.018] \\
MATH & Qwen3-4B & Qwen3-14B + Wanda 30\% & 0.934 & 0.945 & 0.684 & 0.712 & +0.029 [-0.129, +0.191] \\
MATH & Qwen3-4B & Qwen3-4B + AWQ-W4 & 0.934 & 0.929 & 0.684 & 0.541 & -0.142 [-0.251, -0.050] \\
MATH & Qwen3-4B & Qwen3-4B + GPTQ-W4 & 0.934 & 0.912 & 0.684 & 0.660 & -0.023 [-0.140, +0.090] \\
MATH & Qwen3-4B & Qwen3-4B + RTN-W4 & 0.934 & 0.934 & 0.684 & 0.557 & -0.127 [-0.261, +0.010] \\
MATH & Qwen3-4B & Qwen3-4B + RTN-W8 & 0.934 & 0.943 & 0.684 & 0.652 & -0.031 [-0.140, +0.082] \\
MATH & Qwen3-4B & Qwen3-4B + Wanda 30\% & 0.934 & 0.925 & 0.684 & 0.589 & -0.095 [-0.217, +0.012] \\
MATH & Qwen3-4B & Qwen3-8B + AWQ-W4 & 0.934 & 0.948 & 0.684 & 0.667 & -0.017 [-0.146, +0.143] \\
MATH & Qwen3-4B & Qwen3-8B + GPTQ-W4 & 0.934 & 0.919 & 0.684 & 0.732 & +0.048 [-0.083, +0.182] \\
MATH & Qwen3-4B & Qwen3-8B + RTN-W4 & 0.934 & 0.922 & 0.684 & 0.734 & +0.050 [-0.109, +0.216] \\
MATH & Qwen3-4B & Qwen3-8B + RTN-W8 & 0.934 & 0.940 & 0.684 & 0.681 & -0.003 [-0.168, +0.144] \\
MATH & Qwen3-4B & Qwen3-8B + Wanda 30\% & 0.934 & 0.932 & 0.684 & 0.704 & +0.020 [-0.116, +0.158] \\
GPQA & Qwen3-0.6B & Qwen3-4B + GPTQ-W3 & 0.239 & 0.236 & 0.053 & 0.337 & +0.284 [+0.229, +0.342] \\
BBH & Qwen3-1.7B & Qwen3-4B + GPTQ-W3 & 0.757 & 0.783 & 0.010 & 0.192 & +0.182 [+0.123, +0.248] \\
\bottomrule
\end{tabular}
}
  \caption{Natively smaller dense models paired with every compressed variant whose accuracy on the same task is within 0.03: non-terminating share of errors of each, and the difference (compressed $-$ dense, paired 95\% bootstrap CI).}
  \label{tab:matched}
\end{table*}

\begin{table*}[t]
  \centering\scriptsize\setlength{\tabcolsep}{3pt}
  \adjustbox{max width=\linewidth}{\begin{tabular}{llrrrrlrrr}
\toprule
dense & compressed & GB & GB & $\acc$ & $\acc$ & $\Delta\acc$ [95\% CI] & tokens & non-term. & cost \\
 & & dense & compr. & dense & compr. & & ratio & dense / compr. & ratio \\
\midrule
Qwen3-1.7B & Qwen3-4B RTN-W4 & 3.4 & 2.7 & 0.892 & 0.934 & +0.042 [+0.022, +0.064] & 0.98 & 0.053 / 0.037 & 0.74 \\
Qwen3-1.7B & Qwen3-4B AWQ-W4 & 3.4 & 2.7 & 0.892 & 0.929 & +0.037 [+0.017, +0.059] & 0.89 & 0.053 / 0.038 & 0.67 \\
Qwen3-1.7B & Qwen3-4B GPTQ-W4 & 3.4 & 2.7 & 0.892 & 0.912 & +0.020 [-0.001, +0.041] & 1.01 & 0.053 / 0.058 & 0.78 \\
Qwen3-1.7B & Qwen3-4B RTN-W4 (per-ch.) & 3.4 & 2.6 & 0.892 & 0.867 & -0.025 [-0.051, +0.000] & 1.24 & 0.053 / 0.076 & 0.96 \\
Qwen3-1.7B & Qwen3-4B GPTQ-W3 (g64) & 3.4 & 2.4 & 0.892 & 0.816 & -0.076 [-0.103, -0.048] & 1.27 & 0.053 / 0.142 & 0.96 \\
Qwen3-1.7B & Qwen3-4B GPTQ-W3 & 3.4 & 2.3 & 0.892 & 0.575 & -0.317 [-0.365, -0.271] & 2.04 & 0.053 / 0.380 & 2.08 \\
Qwen3-1.7B & Qwen3-4B RTN-W3 & 3.4 & 2.3 & 0.892 & 0.181 & -0.711 [-0.749, -0.672] & 2.50 & 0.053 / 0.774 & 8.08 \\
Qwen3-4B & Qwen3-8B AWQ-W4 & 8.0 & 6.2 & 0.934 & 0.948 & +0.013 [-0.002, +0.029] & 1.08 & 0.045 / 0.035 & 0.82 \\
Qwen3-4B & Qwen3-8B RTN-W4 & 8.0 & 6.2 & 0.934 & 0.922 & -0.013 [-0.032, +0.006] & 1.21 & 0.045 / 0.058 & 0.94 \\
Qwen3-4B & Qwen3-8B GPTQ-W4 & 8.0 & 6.2 & 0.934 & 0.919 & -0.015 [-0.030, -0.002] & 1.11 & 0.045 / 0.059 & 0.87 \\
Qwen3-4B & Qwen3-8B GPTQ-W3 (g64) & 8.0 & 5.5 & 0.934 & 0.859 & -0.075 [-0.103, -0.050] & 1.46 & 0.045 / 0.113 & 1.09 \\
Qwen3-4B & Qwen3-8B GPTQ-W3 & 8.0 & 5.3 & 0.934 & 0.797 & -0.138 [-0.170, -0.106] & 1.51 & 0.045 / 0.172 & 1.17 \\
Qwen3-4B & Qwen3-8B RTN-W4 (per-ch.) & 8.0 & 6.0 & 0.934 & 0.786 & -0.148 [-0.181, -0.117] & 1.45 & 0.045 / 0.170 & 1.28 \\
Qwen3-4B & Qwen3-8B RTN-W3 & 8.0 & 5.3 & 0.934 & 0.223 & -0.711 [-0.747, -0.673] & 2.74 & 0.045 / 0.715 & 7.58 \\
Qwen3-8B & Qwen3-14B GPTQ-W4 & 16.4 & 10.1 & 0.947 & 0.945 & -0.002 [-0.013, +0.010] & 0.86 & 0.034 / 0.029 & 0.54 \\
Qwen3-8B & Qwen3-14B GPTQ-W3 & 16.4 & 8.5 & 0.947 & 0.889 & -0.057 [-0.080, -0.037] & 1.09 & 0.034 / 0.072 & 0.60 \\
Qwen3-8B & Qwen3-14B RTN-W4 & 16.4 & 10.1 & 0.947 & 0.853 & -0.094 [-0.116, -0.074] & 0.70 & 0.034 / 0.022 & 0.48 \\
Qwen3-14B & Qwen3-32B RTN-W4 & 29.5 & 19.7 & 0.953 & 0.958 & +0.005 [-0.023, +0.013] & 0.98 & 0.026 / 0.015 & 0.65 \\
\bottomrule
\end{tabular}
}
  \caption{Quantized Qwen3 models against smaller dense Qwen3 models with at least as much weight memory (MATH-500, 16k): weight memory, accuracy, paired difference in accuracy (compressed $-$ dense, 95\% bootstrap CI), ratio of tokens per query, non-terminating share of traces, and ratio of the decoding cost per correct answer (weight memory $\times$ tokens per correct answer).}
  \label{tab:memory}
\end{table*}

\begin{table*}[t]
  \centering\small\setlength{\tabcolsep}{4pt}
  \adjustbox{max width=\linewidth}{\begin{tabular}{llllll}
\toprule
model & task & GPTQ & acc.\ 512 $\to$ 2048 & $\Delta$ acc. & $\Delta$ non-term.\ vs.\ dense (2048) \\
\midrule
Qwen3-1.7B & MATH & W3 & 0.072 $\to$ 0.001 & -0.071 [-0.093, -0.049] & +0.926 [+0.903, +0.948] \\
Qwen3-1.7B & MATH & W4 & 0.750 $\to$ 0.736 & -0.014 [-0.045, +0.015] & +0.052 [+0.032, +0.075] \\
Qwen3-4B & MATH & W3 & 0.575 $\to$ 0.723 & +0.148 [+0.112, +0.187] & +0.152 [+0.115, +0.189] \\
Qwen3-4B & MATH & W4 & 0.912 $\to$ 0.924 & +0.013 [-0.003, +0.030] & +0.006 [-0.007, +0.019] \\
Qwen3-8B & MATH & W3 & 0.797 $\to$ 0.853 & +0.057 [+0.033, +0.083] & +0.075 [+0.052, +0.098] \\
Qwen3-8B & MATH & W4 & 0.919 $\to$ 0.934 & +0.015 [+0.001, +0.031] & +0.012 [+0.001, +0.023] \\
Qwen3-14B & MATH & W3 & 0.889 $\to$ 0.904 & +0.015 [-0.003, +0.033] & +0.032 [+0.016, +0.048] \\
Qwen3-14B & MATH & W4 & 0.945 $\to$ 0.947 & +0.002 [-0.010, +0.013] & +0.004 [-0.006, +0.014] \\
R1-Llama-8B & MATH & W3 & 0.754 $\to$ 0.751 & -0.003 [-0.034, +0.027] & +0.089 [+0.067, +0.112] \\
R1-Llama-8B & MATH & W4 & 0.887 $\to$ 0.894 & +0.007 [-0.011, +0.026] & +0.003 [-0.010, +0.014] \\
Phi-4-mini & MATH & W3 & 0.032 $\to$ 0.032 & +0.000 [-0.017, +0.017] & +0.655 [+0.617, +0.693] \\
Phi-4-mini & MATH & W4 & 0.839 $\to$ 0.853 & +0.013 [-0.011, +0.038] & +0.028 [+0.017, +0.041] \\
Qwen3-4B & GPQA & W3 & 0.236 $\to$ 0.307 & +0.071 [+0.024, +0.116] & +0.059 [+0.019, +0.097] \\
Qwen3-4B & BBH & W3 & 0.783 $\to$ 0.805 & +0.022 [-0.010, +0.057] & +0.007 [+0.003, +0.014] \\
Qwen3-4B & HumanEval & W3 & 0.387 $\to$ 0.550 & +0.163 [+0.110, +0.221] & +0.320 [+0.264, +0.378] \\
Qwen3-4B & GPQA & W4 & 0.484 $\to$ 0.519 & +0.035 [-0.003, +0.074] & -0.030 [-0.053, -0.010] \\
Qwen3-8B & HumanEval & W3 & 0.848 $\to$ 0.857 & +0.009 [-0.027, +0.047] & +0.046 [+0.021, +0.072] \\
\bottomrule
\end{tabular}
}
  \caption{GPTQ with calibration on 128 sequences of 512 tokens (grid) and of 2,048 tokens (original papers), four samples per problem, 16k budget: accuracy, paired change in accuracy, and paired change in non-termination of the recalibrated model against its dense parent (95\% bootstrap intervals over problems).}
  \label{tab:recal}
\end{table*}

\begin{table*}[t]
  \centering\small\setlength{\tabcolsep}{4pt}
  \adjustbox{max width=\linewidth}{\begin{tabular}{lllll}
\toprule
\multicolumn{5}{l}{\emph{(a) Calibration on 128 sequences of 2,048 instead of 512 tokens (MATH-500)}} \\
model & compressor & acc.\ 512 $\to$ 2048 & $\Delta$ acc. & $\Delta$ non-term. \\
\midrule
Qwen3-4B & GPTQ-W3 & 0.575 $\to$ 0.723 & +0.148 [+0.110, +0.184] & -0.183 [-0.219, -0.147] \\
Qwen3-8B & GPTQ-W3 & 0.797 $\to$ 0.853 & +0.057 [+0.032, +0.083] & -0.062 [-0.089, -0.036] \\
Qwen3-4B & SparseGPT 50\% & 0.229 $\to$ 0.197 & -0.033 [-0.065, -0.001] & +0.053 [+0.020, +0.089] \\
Qwen3-8B & SparseGPT 50\% & 0.482 $\to$ 0.450 & -0.032 [-0.064, -0.003] & +0.009 [-0.022, +0.042] \\
Qwen3-4B & Wanda 50\% & 0.427 $\to$ 0.427 & +0.001 [-0.028, +0.031] & -0.008 [-0.037, +0.019] \\
\midrule
\multicolumn{5}{l}{\emph{(b) FP8 in vLLM on Qwen3-4B, MATH-500, against the same model in bf16}} \\
compressor & FP8 component & accuracy & $\Delta$ acc. & $\Delta$ non-term. \\
\midrule
dense & KV cache & 0.943 & +0.009 [-0.002, +0.021] & -0.005 [-0.014, +0.005] \\
dense & weights + activations & 0.940 & +0.006 [-0.006, +0.018] & -0.007 [-0.018, +0.003] \\
dense & all three & 0.938 & +0.003 [-0.008, +0.016] & -0.005 [-0.017, +0.007] \\
GPTQ-W3 & KV cache & 0.494 & -0.081 [-0.107, -0.057] & +0.079 [+0.052, +0.106] \\
GPTQ-W3 & weights & 0.605 & +0.030 [+0.005, +0.053] & -0.028 [-0.053, -0.003] \\
GPTQ-W3 & weights + activations & 0.596 & +0.021 [-0.006, +0.047] & -0.028 [-0.056, -0.001] \\
GPTQ-W3 & all three & 0.530 & -0.045 [-0.071, -0.020] & +0.028 [+0.001, +0.057] \\
Wanda 50\% & KV cache & 0.374 & -0.053 [-0.081, -0.027] & +0.059 [+0.032, +0.088] \\
Wanda 50\% & weights & 0.422 & -0.005 [-0.032, +0.021] & +0.015 [-0.011, +0.042] \\
Wanda 50\% & weights + activations & 0.418 & -0.008 [-0.032, +0.016] & +0.008 [-0.019, +0.034] \\
Wanda 50\% & all three & 0.370 & -0.057 [-0.082, -0.033] & +0.067 [+0.039, +0.095] \\
\midrule
\multicolumn{5}{l}{\emph{(c) Real llama.cpp kernels against the same weights dequantized and run in vLLM (MATH-500)}} \\
model & format & acc.\ real / simulated & $\Delta$ acc.\ (real $-$ sim.) & $\Delta$ non-term. \\
\midrule
Qwen3-4B & Q3\_K\_S & 0.890 / 0.885 & +0.005 [-0.012, +0.022] & -0.016 [-0.029, -0.004] \\
Qwen3-4B & Q3\_K\_M & 0.903 / 0.906 & -0.003 [-0.013, +0.009] & +0.005 [-0.007, +0.018] \\
Qwen3-4B & Q2\_K & 0.792 / 0.778 & +0.014 [-0.003, +0.032] & -0.029 [-0.048, -0.012] \\
Qwen3-1.7B & Q3\_K\_S & 0.683 / 0.689 & -0.006 [-0.026, +0.013] & +0.002 [-0.018, +0.022] \\
Qwen3-1.7B & Q2\_K & 0.417 / 0.405 & +0.012 [-0.010, +0.033] & -0.056 [-0.081, -0.030] \\
Qwen3-4B & IQ1\_S & 0.000 / 0.000 & +0.000 [+0.000, +0.000] & -0.001 [-0.003, +0.000] \\
\midrule
\multicolumn{5}{l}{\emph{(d) Forced answer at 16k: natural $\to$ forced accuracy, and share of the loss to the dense parent recovered}} \\
model (task) & compressor & natural $\to$ forced & $\Delta$ acc. & recovered \\
\midrule
Qwen3-4B (MATH) & RTN-W3 & 0.181 $\to$ 0.292 & +0.112 [+0.088, +0.134] & 15\% \\
 & Wanda 50\% & 0.427 $\to$ 0.541 & +0.114 [+0.091, +0.140] & 22\% \\
 & GPTQ-W3 & 0.575 $\to$ 0.632 & +0.057 [+0.040, +0.075] & 16\% \\
Qwen3-8B (MATH) & RTN-W3 & 0.223 $\to$ 0.350 & +0.127 [+0.103, +0.152] & 18\% \\
 & Wanda 50\% & 0.504 $\to$ 0.655 & +0.151 [+0.125, +0.179] & 34\% \\
 & GPTQ-W3 & 0.797 $\to$ 0.820 & +0.023 [+0.015, +0.032] & 16\% \\
R1-Llama-8B (MATH) & RTN-W3 & 0.193 $\to$ 0.198 & +0.005 [+0.002, +0.009] & 1\% \\
 & Wanda 50\% & 0.546 $\to$ 0.603 & +0.057 [+0.042, +0.073] & 22\% \\
 & GPTQ-W3 & 0.754 $\to$ 0.776 & +0.022 [+0.012, +0.033] & 43\% \\
Qwen3-4B (GPQA) & RTN-W3 & 0.067 $\to$ 0.199 & +0.133 [+0.104, +0.165] & 30\% \\
 & Wanda 50\% & 0.144 $\to$ 0.230 & +0.086 [+0.061, +0.114] & 23\% \\
 & GPTQ-W3 & 0.236 $\to$ 0.256 & +0.020 [+0.010, +0.033] & 7\% \\
\bottomrule
\end{tabular}
}
  \caption{Robustness checks on MATH-500 and GPQA (single runs, four samples per problem; 300 or 198 problems), with paired 95\% bootstrap intervals over problems. ``Recovered'' in (d) is (forced $-$ natural) / (dense $-$ natural).}
  \label{tab:robust3}
\end{table*}

\begin{table*}[t]
  \centering\scriptsize\setlength{\tabcolsep}{3pt}
  \adjustbox{max width=\linewidth}{\begin{tabular}{llrllll}
\toprule
model & compressor & $\acc_Q$ & $\alpha$ & $\kappa$ & $\Delta$ non-term. & $\Delta$ non-term./err. \\
\midrule
Qwen3-4B & AWQ-W4 (simulated) & 0.929 & 0.98 [0.96, 1.00] & 0.91 [0.90, 0.94] & -0.007 [-0.017, +0.003] & -0.142 [-0.244, -0.050] \\
Qwen3-4B & AWQ-W4 (real kernel) & 0.935 & 0.99 [0.97, 1.00] & 0.91 [0.90, 0.94] & -0.009 [-0.022, +0.004] & -0.132 [-0.273, -0.006] \\
Qwen3-8B & AWQ-W4 (simulated) & 0.947 & 1.01 [0.99, 1.02] & 1.07 [1.04, 1.10] & +0.001 [-0.008, +0.010] & +0.026 [-0.060, +0.122] \\
Qwen3-8B & AWQ-W4 (real kernel) & 0.932 & 1.00 [0.98, 1.01] & 1.07 [1.04, 1.11] & +0.008 [-0.004, +0.021] & -0.011 [-0.133, +0.110] \\
Qwen3-32B & RTN-W4 & 0.958 & 0.99 [0.97, 1.00] & 1.01 [0.97, 1.05] & -0.015 [-0.035, +0.005] & -0.279 [-0.778, +0.008] \\
Qwen3-32B & Wanda 50\% & 0.927 & 0.93 [0.91, 0.97] & 0.79 [0.73, 0.87] & +0.020 [-0.003, +0.045] & +0.058 [-0.160, +0.303] \\
\bottomrule
\end{tabular}
}
  \caption{Real 4-bit kernels and Qwen3-32B (MATH-500, 16k): accuracy, $\alpha$ and $\kappa$ with 95\% bootstrap CIs, and change in non-termination and in the non-terminating share of errors relative to the dense parent (paired 95\% bootstrap CIs).}
  \label{tab:robust}
\end{table*}

\begin{table*}[t]
  \centering\small
  \adjustbox{max width=\linewidth}{\begin{tabular}{lrcccc}
\toprule
variant (task) & $n$ & half-way & onset$-$1k & onset & control \\
\midrule
R1-Llama-8B Wanda 50\% (MATH) & 100 & 5 [2, 9] / 20 [14, 26] & 55 [46, 64] / 68 [60, 74] & 82 [74, 88] / 92 [87, 96] & 2 \\
Qwen3-4B SparseGPT 50\% (MATH) & 100 & 51 [42, 60] / 73 [66, 80] & 74 [66, 82] / 90 [84, 94] & 54 [44, 62] / 98 [96, 100] & 0 \\
Qwen3-4B SparseGPT 2:4 (MATH) & 100 & 96 [92, 98] / 98 [96, 100] & 100 [98, 100] / 100 [98, 100] & 78 [70, 86] / 100 [100, 100] & 2 \\
Qwen3-4B Wanda 50\% (BBH) & 85 & 0 [0, 0] / 32 [25, 41] & 16 [10, 24] / 77 [69, 84] & 49 [40, 58] / 96 [93, 99] & 0 \\
Qwen3-4B Wanda 50\% (GPQA) & 100 & 0 [0, 2] / 24 [18, 32] & 21 [14, 29] / 79 [73, 85] & 60 [52, 68] / 96 [94, 99] & 1 \\
Qwen3-4B Wanda 50\% (MATH) & 100 & 1 [0, 3] / 24 [18, 32] & 8 [3, 12] / 77 [70, 84] & 26 [18, 34] / 96 [94, 98] & 1 \\
Qwen3-4B Wanda 2:4 (MATH) & 100 & 98 [95, 100] / 98 [96, 100] & 100 [98, 100] / 96 [92, 99] & 91 [86, 96] / 100 [98, 100] & 1 \\
Qwen3-8B SparseGPT 50\% (MATH) & 100 & 6 [2, 11] / 30 [22, 37] & 20 [12, 28] / 69 [61, 76] & 40 [30, 48] / 94 [90, 97] & 0 \\
Qwen3-8B Wanda 50\% (MATH) & 100 & 2 [0, 5] / 22 [16, 29] & 13 [7, 20] / 77 [72, 82] & 45 [36, 54] / 94 [90, 98] & 2 \\
R1-Llama-8B RTN-W3 (MATH) & 100 & 16 [10, 22] / 16 [10, 23] & 57 [48, 66] / 68 [60, 76] & 70 [62, 78] / 88 [83, 94] & 3 \\
Qwen3-4B GPTQ-W3 (GPQA) & 100 & 16 [10, 23] / 21 [14, 28] & 68 [59, 77] / 86 [80, 92] & 86 [80, 92] / 95 [91, 98] & 1 \\
Qwen3-4B GPTQ-W3 (MATH) & 25 & 8 [0, 20] / 8 [0, 20] & 42 [24, 62] / 60 [42, 76] & 60 [42, 78] / 72 [56, 86] & 0 \\
Qwen3-4B GPTQ-W3 + rot. (MATH) & 44 & 5 [0, 11] / 15 [7, 25] & 34 [20, 48] / 55 [41, 68] & 31 [18, 44] / 81 [70, 91] & 0 \\
Qwen3-4B RTN-W3 (BBH) & 100 & 80 [72, 86] / 83 [76, 89] & 91 [86, 96] / 94 [91, 98] & 80 [72, 87] / 94 [90, 98] & 0 \\
Qwen3-4B RTN-W3 (GPQA) & 100 & 65 [55, 74] / 81 [74, 88] & 86 [79, 92] / 92 [88, 96] & 83 [76, 90] / 94 [90, 98] & 2 \\
Qwen3-4B RTN-W3 (MATH) & 100 & 47 [38, 57] / 64 [56, 72] & 78 [70, 86] / 85 [79, 90] & 77 [68, 84] / 94 [91, 98] & 0 \\
Qwen3-8B RTN-W3 (MATH) & 100 & 34 [26, 44] / 40 [31, 48] & 74 [66, 82] / 69 [61, 76] & 70 [62, 79] / 78 [71, 84] & 2 \\
\bottomrule
\end{tabular}
}
  \caption{Continuation of pre-loop prefixes: share (\%) of continuations that loop, dense / compressed model, with 95\% intervals bootstrapped over traces; control: the dense model continuing its own traces at the same positions.}
  \label{tab:contfull}
\end{table*}

Per-variant tables that are not printed here, and analyses that do not support a claim of the paper (a writer--reader swap between dense and compressed models, its controls, and decoding interventions), are available from the author on request.

\paragraph{Loops.}
\label{app:loops}
A truncated trace is a loop if its last 2,048 tokens coincide with a shift of themselves by some period $p\le1024$ on at least 90\% of positions; the onset is the first position after which a 64-token window keeps at least 80\% agreement. In variants with $\alpha<0.6$, 69--100\% of truncated traces are loops (57\% for GPTQ-W3 on GPQA), whereas the few truncated traces of mild variants are not. The hazard of entering a loop rises along the trace (Wanda-50\% on Qwen3-4B: from 0.04 to 0.24 onsets per 1k tokens at risk between the first 2k tokens and the 8--16k band), and loops begin late (median onsets 4k--12k tokens, against a dense median length of 3.8k), except for the most damaged Qwen3-1.7B variants.

\paragraph{Budget curves.}
We fit $\acc_Q(b)=\alpha\,\acc_D(b/\kappa)$ by least squares on 24 log-spaced budgets between 512 and 16,384 tokens, with the dense curve interpolated linearly in $\log b$ and held at its 16k value beyond the measured range (Figure~\ref{fig:budget}, Table~\ref{tab:alpha}), minimizing over $\alpha\ge0$ and $\log\kappa$ with Nelder--Mead from several starts; intervals refit 200 joint resamples of problems. A power transform of the dense curve fits the typical variant equally well, an additive shift and an affine map fit worse, and the form above has the smallest worst-case error, in sample and when fitted up to 8k and used to predict 8k--16k. We report $\kappa$ only for $\alpha\ge0.3$. Refitting on the problems that both models solve at least once, $\kappa$ stays on the same side of 1 in 38 of 42 variants, with a median ratio of 1.01 to the full-set estimate (range 0.99--1.29); among the 17 variants with $\kappa<1$, 13 keep $\kappa<1$%
; for Wanda-50\% on Qwen3-4B and 8B, $\kappa$ moves from 0.86 and 0.97 to 1.10 and 1.17, so their apparent speed-up reflects the problems that remain.

\paragraph{Budget extension.}
Every truncated trace is continued by another 16k tokens with the same model and sampler (all long traces without a loop and up to 200 sampled loops per variant, reweighted; Table~\ref{tab:extend}). Comparisons with smaller dense models keep their direction at 32k (e.g., Qwen3-1.7B GPTQ-W4 at 0.803 against Qwen3-0.6B at 0.750, with non-termination of 0.049 against 0.010).

\paragraph{Mechanism.}
\label{app:mech}
\emph{Self-reinforcement:} for six variants (Qwen3-4B RTN-W4, GPTQ-W3, Wanda-50\%, RTN-W3; Qwen3-8B Wanda-50\%, GPTQ-W3), we draw 150 positions between 512 and 6,000 tokens before any loop onset, take the next 64 tokens as a span, append seven copies of it to the context and measure the mean probability of each copy under both models. The compressed minus dense rise from copy 1 to copy 6 is $-0.011$ to $+0.030$ on dense contexts and $-0.077$ to $-0.009$ on compressed ones. Before the onset, the per-token divergence between the two models on the compressed model's own traces falls sharply in the last 1k tokens ($-0.04$ to $-0.21$), because both predict the repetitive text that precedes a loop.
\emph{Continuation of looped prefixes:} up to 100 traces per variant with a loop starting after 3,072 tokens (25 for Qwen3-4B GPTQ-W3 on MATH, 44 with rotation, 85 for Wanda-50\% on BBH), cut half-way to the onset, 1k tokens before it and at it, with two continuations of up to 4,096 tokens each (Table~\ref{tab:contfull}). When the dense model loops from the onset, it reproduces the compressed model's loop in 59--96\% of cases (8-gram Jaccard similarity above 0.5).
\emph{Unselected prefixes:} up to 100 traces per source still generating at 2k, 4k and 8k tokens, sampled with a fixed seed regardless of outcome; prefixes already looping, or at 2k with more than half of their 16-grams repeated, are excluded, as fixed in the code before the run.

\paragraph{Real kernels and a larger model.}
\label{app:robust}
For the released AWQ-W4 checkpoints we generate with real 4-bit kernels in vLLM (Table~\ref{tab:robust}). For lower bit widths we run GGUF checkpoints of Qwen3-4B and 1.7B (Q3\_K\_S, Q3\_K\_M, Q2\_K, IQ1\_S) with the CUDA kernels of llama.cpp (commit 8d35ba4) and the same prompts, budget and sampler, and compare each with its weights dequantized to bfloat16 in vLLM (Table~\ref{tab:robust3}(c)). Qwen3-32B is compressed with RTN-W4 and Wanda-50\% and evaluated on a fixed sample of 100 MATH problems; GPTQ and a 3-bit checkpoint did not fit our memory and storage. For Qwen3-32B, with RTN-W4 it reaches 0.958 ($\alpha=0.99$, $\kappa=1.01$), and its non-termination does not change significantly (-0.015 [-0.035, +0.005]); with Wanda 50\% it reaches 0.927 ($\alpha=0.93$, $\kappa=0.79$), and its non-termination does not change significantly (+0.020 [-0.003, +0.045])%
.

\paragraph{Pre-registration.}
\label{app:prereg}
The rule, metric definitions, held-out set and success criteria were written to a dated file whose SHA-256 hash can be provided on request, before any held-out data were generated. The file was committed to a version-controlled repository on 14 October 2026 and pushed to a hosted remote, which timestamps it independently of the author. The held-out set consisted of Qwen3-14B with five compressors and of three new compressors on Qwen3-4B and Qwen3-8B.

\section{Additional results}
\label{app:negative}
\label{app:interventions}

\paragraph{Negative results.}
Per-token KL and total variation under teacher forcing rank the collapse loss well (Spearman 0.93--0.94 over 23 variants), and a probe of 1k-token continuations reaches 0.97, but none predicts $\kappa$ in the mild regime ($|\rho|\le0.58$); an estimator based on the performance-difference lemma \citep{kakade2002approximately} has variance orders of magnitude above the signal. The pre-registered rule (thinking protects compressed models when token-level total variation is below 0.114) predicted the sign for 9 of 10 held-out points, but its monotonicity criterion failed (Spearman $+0.81$ instead of at most $-0.6$), no held-out point fell above the threshold, and Qwen3-14B with RTN-W4 is a counterexample. A two-clock competing-risks model predicts 32k accuracy worse than the dilation fit (median error 0.083 against 0.021 over 12 variants).

\paragraph{Equal memory and early exit.}
Of 18 pairs, the compressed model is more accurate in 2, less accurate in 10 and not distinguishable in 6; it uses more tokens per query in 12 (median ratio 1.16)%
 (Table~\ref{tab:memory}); uncalibrated RTN-W4 is less reliable (Qwen3-14B: $-0.094$). Early exit lowers the point estimate of accuracy in 2 of the 67 models and variants (by at most 0.003) and none significantly: no 95\% interval lies entirely below zero, and the lowest lower bound of the per-variant intervals is -0.0075; these are marginal intervals, not a simultaneous bound on the loss across variants, and the absence of a significant loss is not a demonstration of equivalence. On the 14 dense models, accuracy changes by at most +0.005 and the detector fires on at most 1.1\% of traces. Under severe compression, accuracy rises in 18 of 23 variants while generation uses up to 77\% fewer tokens. The gains concentrate in the loop-dominated compressors: for Qwen3-4B and 8B with RTN-W3 and Wanda-50\%, accuracy rises by +0.042 to +0.167 with 29--64\% fewer tokens, whereas GPTQ-W3 changes by at most +0.015. False positives, traces on which the detector fires that would have ended with a correct answer, are at most 2.9\% of traces%
. Across the 7 detector settings, the share of looped traces detected ranges from 0.97 to 1.00, the share of reasoning tokens saved under severe compression from 0.29 to 0.39, and the detector fires on at most 0.16\% of the dense and mild traces that would have ended correctly (at most 4.1\% in any single dense or mild variant). One check of the default window costs 1.9\,ms of CPU time, against 0.7--1.8\,s to generate the 256 tokens between checks for a single request with Qwen3-1.7B to 8B in our setup%
.

\paragraph{Decoding interventions.}
A repetition penalty of 1.1 raises Qwen3-4B accuracy from 0.43 to 0.59 (Wanda-50\%), from 0.18 to 0.29 (RTN-W3) and from 0.58 to 0.63 (GPTQ-W3), and leaves the dense model unchanged. Rolling back to 64 tokens before a detected onset and resampling recovers only 3--15\% of looped traces. The dense model is insensitive to temperature between 0.3 and 1.3 (0.933--0.940), whereas Wanda-50\% scores 0.27, 0.43 and 0.58 at 0.3, 0.6 and 1.0, RTN-W3 0.08, 0.18 and 0.25, and GPTQ-W3 barely changes above 0.6.

\end{document}